%% file: main.tex
\documentclass{article}

\usepackage{iclr2027_conference,times}

\usepackage{amsmath,amsfonts}

\usepackage{booktabs}
\usepackage{multirow}
\usepackage{graphicx}
\usepackage{tabularx}
\usepackage{array}
\usepackage{float}
\usepackage{capt-of}
\usepackage{placeins}
\usepackage{wrapfig}

\usepackage[table]{xcolor}

\newcommand{\meanstd}[2]{%
  #1{\scriptsize\,\textpm#2}%
}

\newcommand{\meanstdb}[2]{%
  \textbf{#1}{\scriptsize\,\textbf{\textpm#2}}%
}
\usepackage{amssymb}
\usepackage{amsthm}

\usepackage{algorithm}
\usepackage{algorithmic}

\usepackage{xurl}
\usepackage{hyperref}

\newtheorem{lemma}{Lemma}
\newtheorem{proposition}{Proposition}
\newtheorem{corollary}{Corollary}

\title{When Mismatches Overlap: Concurrent Verification for Speculative Decoding}

\author{%
\textbf{Zhenzhen Shen}$^{1}$, \textbf{Xiang Li}$^{2,3,4}$,
\textbf{Lili Niu}$^{5}$, \textbf{Yang Xu}$^{1,6}$, \\
\textbf{Juan Luo}$^{5}$, \textbf{Liantao Wu}$^{7}$,
\textbf{Honglong Chen}$^{8}$, \textbf{Peng Sun}$^{5,9,10}$%
\thanks{Corresponding author.}\\[0.45ex]
\normalfont
\parbox{0.95\textwidth}{%
  \raggedright
  $^{1}$\,College of Cyber Science and Technology, Hunan University, Changsha~410082, China\hspace{1em}%
  $^{2}$\,Shenzhen Loop Area Institute, Shenzhen, China\hspace{1em}%
  $^{3}$\,Shenzhen Institute of Artificial Intelligence and Robotics for Society, Shenzhen, China\hspace{1em}%
  $^{4}$\,School of Science and Engineering, The Chinese University of Hong Kong, Shenzhen, China\hspace{1em}%
  $^{5}$\,College of Computer Science and Electronic Engineering, Hunan University, Changsha~410082, China\hspace{1em}%
  $^{6}$\,Yuelushan Center for Industrial Innovation, Changsha~410082, China\hspace{1em}%
  $^{7}$\,College of Control Science and Engineering, China University of Petroleum (East~China), Qingdao, China\hspace{1em}%
  $^{8}$\,Shanghai Key Laboratory of Trustworthy Computing, Software Engineering Institute, East China Normal University, Shanghai, China\hspace{1em}%
  $^{9}$\,State Key Laboratory of Internet Architecture, Tsinghua University, Beijing~100084, China\hspace{1em}%
  $^{10}$\,The State Key Laboratory of Blockchain and Data Security, Zhejiang University, Hangzhou~310027, China%
}\\[0.45ex]
\texttt{zhenzhenshen@hnu.edu.cn, 220019035@link.cuhk.edu.cn} \\
\texttt{s251000761@hnu.edu.cn, xuyangcs@hnu.edu.cn, juanluo@hnu.edu.cn} \\
\texttt{ltwu@sei.ecnu.edu.cn, chenhl@upc.edu.cn, psun@hnu.edu.cn}
}

 \iclrfinalcopy

\begin{document}

\maketitle

\input{sections/00_abstract}
\begingroup
\setlength{\textfloatsep}{10pt}
\input{sections/01_introduction}
\input{sections/02_related_work}
\input{sections/03_problem_formulation}
\input{sections/04_method}
\input{sections/05_01_experimental_setup}
\par\endgroup
\begingroup
\setlength{\textfloatsep}{11pt}
\setlength{\floatsep}{7pt}
\setlength{\intextsep}{8pt}
\input{sections/05_02_performance_comparison}
\input{sections/05_03-04_ablation_and_verifier_parameter_analysis}
\input{sections/05_05_batch_size_scalability}
\input{sections/06_conclusion}
\par\endgroup

\input{sections/ai_use_statement}
\input{sections/reproducibility_statement}

\subsubsection*{Acknowledgments}

This work was supported in part by the National Natural Science Foundation of China under Grant 62672177, Grant 62472158, Grant 62522208, Grant 62472163, Grant 62372163, Grant 62672514, in part by the Science and Technology Program of Hunan Province under Grant 2024RC3102, Grant 2024RC1033, in part by the Key Research and Development Program of Hunan Province under Grant 2026AQ2034, in part by the Independent Research Fund of State Key Laboratory of Internet Architecture under No. HLW2026ZD06, Beijing 100084, China, in part by the Hunan Provincial Department of Education Excellent Youth Project under Grant 25B0047, in part by the Open Research Fund of The State Key Laboratory of Blockchain and Data Security, Zhejiang University, in part by the Project of Yuelushan Center for Industrial Innovation under Grant 2025YCII0215, in part by the National Cryptologic Science Fund of China under Grant 2026NCSF01014, in part by the Shandong Provincial Taishan Scholar Program, China, under Grant tsqn202312133, and in part by the Shandong Provincial Natural Science Foundation, China, under Grant ZR2025MS984.

\begingroup
\interlinepenalty=10000
\bibliography{references}
\bibliographystyle{iclr2027_conference}
\endgroup

\clearpage
\appendix
\input{appendices/appendix2}

\end{document}

%% file: sections/00_abstract.tex
\begin{abstract}
Speculative decoding (SD) accelerates large language model inference by verifying multiple draft tokens in a single target-model pass. Strict verification stops at the first mismatch and discards all remaining drafts, even though the target model has already computed predictions for later positions. Deferred verification addresses this waste by treating subsequent target outputs as evidence: instead of rejecting a mismatch immediately, the verifier continues and resolves it based on what follows. However, a later mismatch can arise before an earlier one is resolved, leaving multiple verification decisions pending simultaneously. Existing methods focus on the earliest pending mismatch: a later mismatch triggers rejection instead of becoming an independent verification decision, limiting draft reuse. We introduce PEND, a concurrent verifier that maintains a separate state for each pending mismatch while sharing subsequent target predictions across them. PEND adapts evidence requirements to target-relative support, weights subsequent observations by target confidence, and commits a draft segment only after all pending mismatches resolve. Using only cached target outputs from the current verification pass, PEND improves throughput by 46.6-70.3\% (57.2\% on average across the evaluated settings) relative to vanilla SD across two model families and four benchmarks, while keeping task quality close to strict verification and achieving better quality-efficiency trade-offs than recent deferred-verification baselines.
\end{abstract}

%% file: sections/01_introduction.tex
\section{Introduction}
\label{sec:introduction}

Speculative decoding (SD) accelerates autoregressive large language model (LLM) inference by using a lightweight draft model to propose multiple tokens and a larger target model to verify them in parallel~\citep{leviathan2023fast,xia2023speculative,chen2023sampling}. Under strict verification, the decoder stops at the first mismatch: it accepts all preceding draft tokens, emits the target prediction at the mismatch position, and discards the remaining draft suffix. Because the target has already computed predictions for every later draft position in the same forward pass, this first-mismatch rule leaves already-computed target information unused.

Relaxed verification methods allow some mismatches to survive strict rejection. One approach uses richer evidence available at the mismatch itself, such as learned validity signals or target-model confidence \citep{judge_decoding2025,mars2026}. While more permissive than exact matching, these methods still resolve each mismatch locally, without considering subsequent target predictions. Deferred-verification methods postpone mismatch resolution and treat subsequent target outputs as additional evidence \citep{fly2026,linguaspec2026}. This continuation strategy brings already-computed post-mismatch information into the verification decision. When the evidence is strong enough, a deferred mismatch can be accepted; otherwise, it remains pending or gets rejected. Nevertheless, deferral introduces a new challenge: another mismatch may arise before an earlier one resolves, leaving multiple verification decisions pending simultaneously.

\begin{figure}[t]
    \centering
    \includegraphics[width=0.92\linewidth]{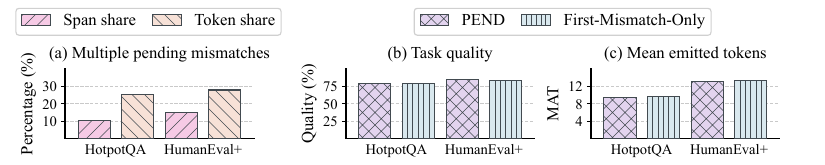}
    \caption{Concurrent pending mismatches occur in practice, and mismatch-specific tracking matters. (a) Under the evaluated continuation setting, the fractions of verification spans and processed token positions containing multiple simultaneously pending mismatches. (b, c) Full PEND versus First-Mismatch-Only: tracking only the earliest pending mismatch yields lower task quality at similar MAT. Quality is measured by answer F1 on HotpotQA and Pass@1 on HumanEval+, respectively.}
    \label{fig:motivation}
\end{figure}

This concurrent challenge is not an edge case. As shown in Figure~\ref{fig:motivation}, multiple mismatches remain simultaneously unresolved in 10.39\% of verification spans on HotpotQA and 15.00\% on HumanEval+, affecting 25.60\% and 28.04\% of processed token positions, respectively \citep{hotpotqa2018,evalplus2023}. Tracking only the earliest pending mismatch yields a similar mean number of emitted tokens per draft round (MAT), but it leads to lower task quality than independently tracking all pending mismatches throughout verification.

Existing deferred-verification methods do not address how to handle multiple
mismatches that remain pending simultaneously \citep{fly2026,linguaspec2026}.
This concurrent setting poses three coupled challenges.
First, mismatches differ in how strongly the target supports the draft token
relative to its top choice.
A draft token far below the target's top choice should require stronger
continuation evidence than one that is nearly competitive, but how should the
required evidence scale with this disagreement?
Second, subsequent predictions differ in informativeness.
A target distribution with a large separation between its top two choices is
more decisive than one whose leading choices are nearly tied, yet a binary
match signal treats them identically.
Third, later observations may simultaneously inform multiple pending
mismatches.
Because these mismatches arise at different positions and accumulate different
evidence histories, they may require different amounts of evidence and resolve
at different times.
A concurrent verifier must therefore account for mismatch-specific
verification burdens and observation-specific informativeness while
coordinating overlapping decisions.

We introduce PEND to address concurrent mismatch verification. PEND tracks each deferred mismatch separately while sharing subsequent target evidence across pending mismatches. \textit{Target-support-adaptive mismatch verification} uses target-relative support to determine whether a mismatch should be deferred and how much continuation evidence it requires. Mismatches with weaker target-relative support face a higher verification burden. Once deferred, \textit{confidence-weighted evidence accumulation} weights subsequent target predictions by the separation between the target's top two choices, allowing more decisive observations to contribute more strongly. When several mismatches remain pending, \textit{mismatch-specific concurrent resolution} maintains a separate evidence history and completion condition for each while allowing the same later observation to update multiple earlier pending mismatches. This separation-with-sharing design lets overlapping mismatches resolve independently and at different times. PEND commits a draft segment only after all pending mismatches resolve. If any remain unresolved when the fixed continuation window ends, PEND rejects the segment. PEND operates entirely on target outputs from the current verification pass, requiring neither additional forward passes nor a learned verifier.

\textbf{In summary, our contributions are threefold.}
\textit{First}, we identify and characterize concurrent pending mismatches as a distinct
challenge in deferred verification, and show that tracking only the earliest
pending mismatch yields similar MAT but lower task quality.
\textit{Second}, we introduce PEND, a concurrent verifier that tracks pending mismatches
separately while sharing subsequent target evidence across them, allowing
overlapping mismatch decisions to resolve independently.
\textit{Third}, across two draft-target model families and four benchmarks,
PEND improves throughput over vanilla SD by 46.6-70.3\%
(57.2\% on average) while maintaining task quality close
to strict verification and achieving better quality-efficiency trade-offs than recent deferred-verification baselines.

%% file: sections/02_related_work.tex
\section{Related Work}
\label{sec:related-work}

Early SD methods adopt strict verification, where draft reuse ends at the first mismatch \citep{leviathan2023fast,xia2023speculative,chen2023sampling}.
Subsequent work has relaxed this boundary in two ways.
Distribution-preserving methods broaden or restructure speculative acceptance while retaining exact target-distribution guarantees.
Representative approaches include block- and tree-based verification
\citep{block_verification2025,traversal_verification2025},
optimal-transport-based acceptance \citep{spectr2023},
and multi-draft verification \citep{spechub2024,optimal_multidraft2025,canonical_multidraft2025}.
Such guarantees are important when exact sampling fidelity is required, but they also constrain how freely mismatching draft tokens can be retained.
Relaxed verification instead allows departures from exact distributional equivalence in exchange for more flexible draft reuse and potentially higher decoding efficiency. PEND belongs to this relaxed-verification family. We organize relaxed verifiers along a key axis: whether a mismatch is resolved using only evidence available at that position (local-evidence relaxed verification) or additionally using subsequent target outputs (continuation-evidence relaxed verification).

\noindent\textbf{Local-Evidence Relaxed Verification.}
Local-evidence methods resolve each mismatch using only information available at the mismatch position.
Learned approaches introduce supervised or learned verification mechanisms~\citep{judge_decoding2025,autojudge2025,selfjudge2025,diversed2026}.
Training-free approaches instead derive verification rules directly from model outputs, using signals such as draft-target distribution divergence, probability thresholds, decision margins, alignment information, or draft-to-top-1 probability ratios
\citep{bild2023,fsd2025,aasd2025,mars2026,adaptivespec2026}.
Although these signals differ, verification remains position-local: target outputs at later positions do not enter the decision for that mismatch.

\noindent\textbf{Continuation-Evidence Relaxed Verification.}
Continuation-evidence methods defer mismatch resolution, allowing subsequent target outputs to contribute additional evidence. FLy~\citep{fly2026} uses an entropy gate to determine whether a mismatch may be deferred and then evaluates a fixed lookahead window. Crucially, when a later mismatch is encountered, FLy rejects the earlier deferred mismatch rather than creating a second pending verification state.
LinguaSpec~\citep{linguaspec2026} instead adapts probability thresholds and verification-window lengths using linguistic categories such as content and function words. Neither formulation addresses the case where a later mismatch arises before an earlier one has resolved: multiple verification decisions are then simultaneously pending, yet no separate mismatch-specific evidence states are maintained. Prior studies also exploit future or nonlocal information through future-prefix lookahead, retrospective assessment of draft continuations, and semantic- or reasoning-level signals
\citep{look_before_you_leap2026,reflective_verification2025,lookahead_reasoning2025}.
By contrast, PEND separates decisions while sharing evidence: each pending mismatch maintains its own evidence history and completion condition, while the same causally subsequent cached target outputs may update multiple earlier pending mismatches.

%% file: sections/03_problem_formulation.tex
\section{Problem Statement}
\label{sec:problem}

Given a context $x$ and a token vocabulary $\mathcal{Y}$, the draft model proposes a length-$K$ candidate span $d_{1:K}=(d_1,\ldots,d_K)\in\mathcal{Y}^K$, where $K\geq 1$. For any positive integer $n$, let $[n]:=\{1,\ldots,n\}$. For $1\leq a\leq b\leq K$, write $d_{a:b}:=(d_a,\ldots,d_b)$, and for $t\in[K+1]$, write $d_{<t}:=d_{1:t-1}$, with $d_{<1}$ denoting the empty sequence. After accounting for the remaining generation budget and any end-of-sequence token produced by the draft model, let $V\in[K]$ denote the valid verification length, so that $d_{1:V}$ is the valid candidate span.

Let $p_T(\cdot\mid\cdot)$ denote the target model's next-token conditional distribution. A single target-model verification pass produces, for each $t\in[V+1]$,
\begin{equation}
q_t(\cdot)
:=
p_T(\cdot\mid x,d_{<t}).
\label{eq:target-distribution}
\end{equation}
In particular, $q_{V+1}(\cdot)=p_T(\cdot\mid x,d_{1:V})$ is the next-token distribution conditioned on the full valid candidate span. For each $t\in[V+1]$, let $y_t^\star\in\mathcal{Y}$ be the token selected from $\operatorname*{arg\,max}_{v\in\mathcal{Y}}q_t(v)$ by a fixed deterministic tie-breaking rule.

Under greedy verification, define the mismatch set $\mathcal{M}:=\{t\in[V]:d_t\neq y_t^\star\}$. If $\mathcal{M}=\varnothing$, strict verification accepts all $V$ draft tokens and additionally emits $y_{V+1}^\star$ as a bonus token. Otherwise, let $m_0<\cdots<m_{J-1}$ denote the elements of $\mathcal{M}$, where $J:=|\mathcal{M}|$. Strict verification stops at the first mismatch $m_0$: it accepts $d_{<m_0}$, emits $y_{m_0}^\star$, and discards the remaining draft suffix $d_{m_0:V}$.

Importantly, although strict verification stops draft reuse at $m_0$, the same target-model pass has already computed $q_t$ for every $t\in[V+1]$. For any $t>m_0$, Equation~(\ref{eq:target-distribution}) shows that $q_t$ remains conditioned on the draft prefix $d_{<t}$ rather than on a prefix in which an earlier mismatch has been corrected. We refer to these post-mismatch distributions as \emph{cached target information} along the current draft trajectory.

To formalize deferred verification, for $m\in\mathcal{M}$ and $t\in[V]$ with $t\geq m$, we say that the mismatch at $m$ is \emph{pending} at $t$ if its verification decision remains unresolved after considering cached target information through position $t$. Concurrent pending mismatches occur at $t$ when at least two distinct mismatches are pending simultaneously. This is distinct from merely having multiple mismatches in $d_{1:V}$: their verification decisions must overlap in time.

Because pending mismatches may originate at different draft positions, a later cached target distribution can be causally subsequent to multiple unresolved mismatches and thus provide evidence for several pending decisions at once. We therefore study verification beyond the first mismatch using only the valid candidate span $d_{1:V}$ and the cached target distributions $\{q_t\}_{t=1}^{V+1}$ from the current target-model pass, without additional target-model calls, while allowing multiple mismatch decisions to remain pending concurrently. Our goal is to improve draft reuse and decoding efficiency while preserving generation quality as closely as possible relative to strict verification.

%% file: sections/04_method.tex
\section{Method}
\label{sec:method}

\subsection{Overview}
\label{sec:method-overview}

\begin{figure}[t]
    \centering
    \includegraphics[width=0.90\linewidth]{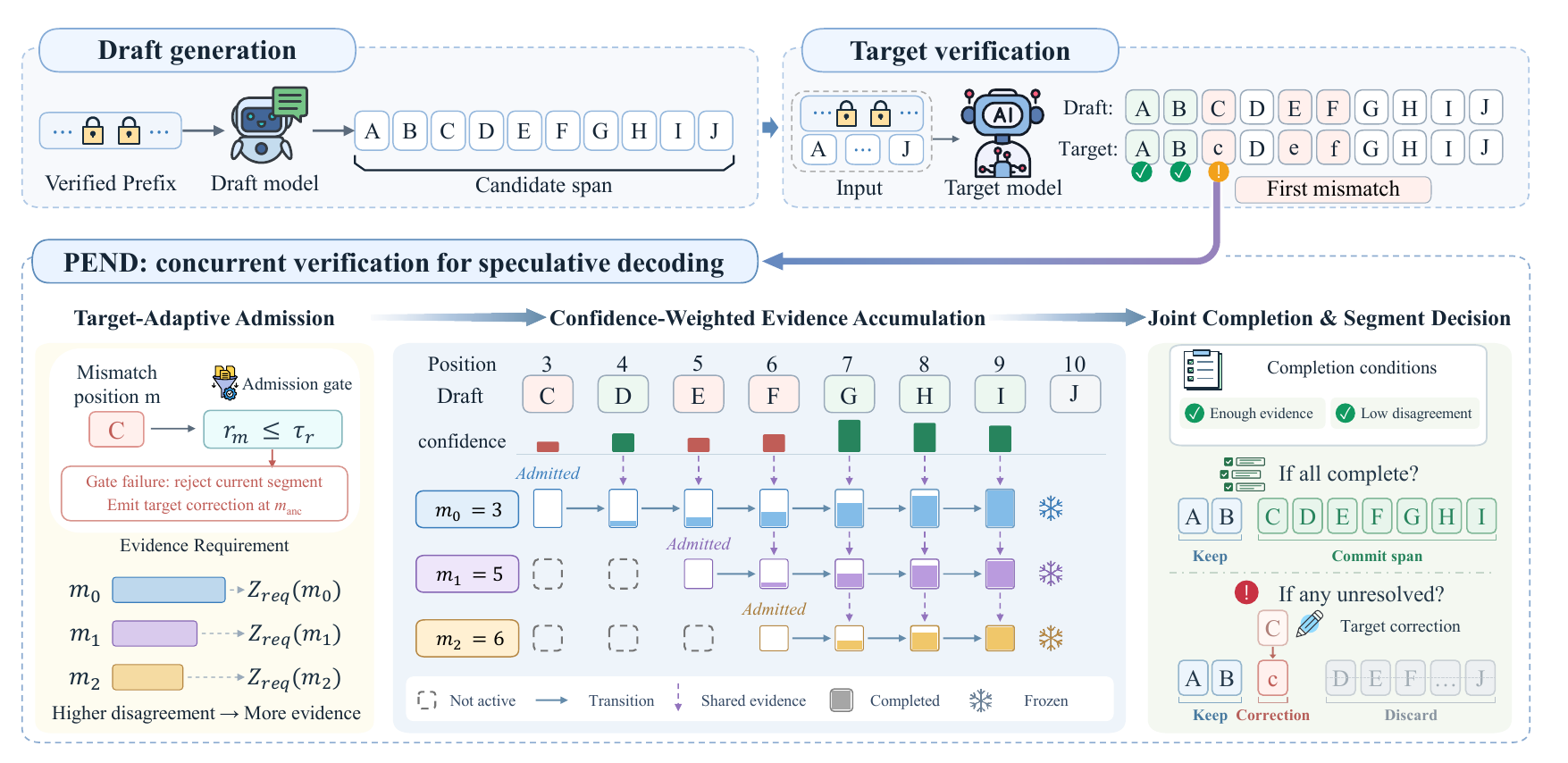}
    \caption{
Overview of PEND within a single verification pass. The verifier combines target-support adaptive mismatch verification, confidence-weighted evidence accumulation, and mismatch-specific concurrent resolution using only cached outputs from the current target model pass.
}
    \label{fig:method-overview}
\end{figure}

Concurrent verification raises three coupled questions: which mismatches are eligible for deferral and how much continuation evidence each should require, how subsequent cached target outputs should be weighted, and how overlapping pending mismatches should be resolved. PEND addresses these questions with three mechanisms. \textbf{Target-Support-Adaptive Mismatch Verification} (\S\ref{sec:local-obligation}) uses target-relative support to determine mismatch admission and the required continuation evidence. \textbf{Confidence-Weighted Evidence Accumulation} (\S\ref{sec:continuation-consistency}) weights subsequent cached target outputs by target decisiveness. \textbf{Mismatch-Specific Concurrent Resolution} (\S\ref{sec:causal-joint-commit}) maintains a separate evidence history and completion condition for each pending mismatch while allowing the same causally later observations to contribute to multiple pending mismatches. Figure~\ref{fig:method-overview} illustrates how these mechanisms interact within a single verification pass of PEND. Each continuation-verification invocation uses a fixed continuation horizon and commits a draft segment only after every pending mismatch satisfies its completion conditions. PEND uses only cached target outputs from the current verification pass and requires no additional target-model forward pass.

\subsection{Target-Support-Adaptive Mismatch Verification}
\label{sec:local-obligation}

Mismatches differ in how strongly the target model supports the draft token relative to its top choice. PEND uses this support both for admission to continuation verification and for setting the required continuation evidence.

For each draft position $t\in[V]$, let $q_t^{(1)}:=q_t(y_t^\star)$ and $q_t^{(d)}:=q_t(d_t)$ denote the target probabilities of the top-1 token and the draft token. We define the target-relative local disagreement as
\begin{equation}
    r_t
    :=
    1-\frac{q_t^{(d)}}{q_t^{(1)}},
    0\leq r_t<1.
    \label{eq:local-disagreement}
\end{equation}
An exact match has $r_t=0$; larger $r_t$ indicates weaker target-relative support for the draft token.

A mismatch at position $m$ is admitted only if
\begin{equation}
    r_m\leq\tau_r,
    \label{eq:local-admission}
\end{equation}
where $0<\tau_r<1$ is the local admission threshold. Gate failure rejects the current unresolved segment as described in Section~\ref{sec:causal-joint-commit}; otherwise, the mismatch remains pending.

For an admitted mismatch, define the normalized local disagreement
\begin{equation}
    \rho_m
    :=
    \frac{r_m}{\tau_r},
    \label{eq:risk-normalization}
\end{equation}
and the required continuation-evidence mass
\begin{equation}
    Z_{\mathrm{req}}(m)
    :=
    Z_0+\lambda_Z\rho_m,
    \label{eq:risk-obligation}
\end{equation}
where $Z_0>0$ is the base requirement and $\lambda_Z\geq0$ controls its dependence on local disagreement. Thus, admitted mismatches with weaker target-relative support require more continuation evidence.

We also define the target-relative local log regret $\ell_m:=\log\frac{q_m^{(1)}}{q_m^{(d)}}=-\log(1-r_m)$. Equation~(\ref{eq:local-admission}) is equivalently expressed as $\ell_m\leq-\log(1-\tau_r)$, and $Z_{\mathrm{req}}(m)$ is nondecreasing in $\ell_m$ over the admissible range. Appendix~\ref{app:proof-local-regret} gives the corresponding deterministic local-regret bounds.

\subsection{Confidence-Weighted Evidence Accumulation}
\label{sec:continuation-consistency}

Later target predictions vary in informativeness. PEND weights each cached observation by the separation between the target model's top two choices.

For each draft position $t\in[V]$, define the runner-up probability $q_t^{(2)}:=\max_{v\in\mathcal{Y}\setminus\{y_t^\star\}}q_t(v)$. Using $q_t^{(1)}$ from Section~\ref{sec:local-obligation}, define the confidence weight
\begin{equation}
    c_t
    :=
    1-\frac{q_t^{(2)}}{q_t^{(1)}},
    0\leq c_t<1.
    \label{eq:target-confidence}
\end{equation}
Thus, $c_t$ is the relative probability margin between the target model's top two choices, a monotone function of the corresponding logit gap. We use it to weight target decisiveness rather than as a calibrated correctness probability.

For an admitted mismatch at position $m$ and any $t\in[V]$ with $t\geq m$, define
\begin{equation}
    N_m(t)
    :=
    \sum_{j=m+1}^{t} c_j r_j,
    \quad
    Z_m(t)
    :=
    \sum_{j=m+1}^{t} c_j,
    \label{eq:continuation-statistics}
\end{equation}
where an empty sum is zero, and the normalized continuation disagreement
\begin{equation}
    D_m(t)
    :=
    \frac{N_m(t)}{Z_m(t)+\epsilon},
    \label{eq:continuation-disagreement}
\end{equation}
with numerical stabilizer $\epsilon>0$.

Here, $Z_m(t)$ is the accumulated evidence mass and $D_m(t)$ its confidence-weighted disagreement. A zero-disagreement observation ($r_j=0$) increases $Z_m$ without increasing $N_m$; otherwise, position $j$ contributes $c_jr_j$ to $N_m$. These statistics are updated only while mismatch $m$ remains pending and, together with $Z_{\mathrm{req}}(m)$, determine completion in Section~\ref{sec:causal-joint-commit}. Appendix~\ref{app:continuation-certificate} gives the corresponding deterministic continuation-regret certificate.

\subsection{Mismatch-Specific Concurrent Resolution}
\label{sec:causal-joint-commit}

When multiple mismatches are pending, PEND maintains a separate verification state for each mismatch while sharing causally subsequent cached observations across eligible states.

\paragraph{Shared boundary and concurrent updates.}
Each continuation-verification invocation is anchored at the next mismatch after the currently accepted or committed prefix and terminates when the anchored unresolved segment is committed or rejected. Let $m_{\mathrm{anc}}$ denote the anchoring mismatch; for the first invocation, $m_{\mathrm{anc}}=m_0$. The shared verification boundary is
$B:=\min\{m_{\mathrm{anc}}+W_{\max},V\}$,
where $W_{\max}\geq1$ bounds the number of positions examined strictly after $m_{\mathrm{anc}}$. Later mismatches instantiate additional pending states but do not reset or extend $B$.

PEND scans $t=m_{\mathrm{anc}},\ldots,B$ in order. At each position, the cached observation summarized by $(c_t,r_t)$ first updates every pending mismatch $m<t$ through Equation~(\ref{eq:continuation-statistics}). If $t$ is itself a mismatch, PEND then applies the admission rule in Equation~(\ref{eq:local-admission}): gate failure rejects the segment anchored at $m_{\mathrm{anc}}$, whereas admission initializes a new pending state with $N_t(t)=Z_t(t)=0$ and evidence requirement $Z_{\mathrm{req}}(t)$. Completion is tested only after this admission step, so position $t$ may support earlier pending mismatches but cannot serve as continuation evidence for the state created at $t$ itself.

Despite sharing observations, the states remain mismatch-specific. For each mismatch $m$, $Z_{\mathrm{req}}(m)$ is fixed at admission from its local disagreement, while $N_m(t)$ and $Z_m(t)$ accumulate only causally subsequent observations while $m$ remains pending. Appendix~\ref{app:proof-causal-completeness} formalizes this separability.

\paragraph{Per-mismatch completion and joint commitment.}
A pending mismatch $m$ completes after processing position $t$ when
\begin{equation}
    Z_m(t)\geq Z_{\mathrm{req}}(m)
    \quad\text{and}\quad
    D_m(t)\leq\tau_D,
    \label{eq:state-completion}
\end{equation}
where $0\leq\tau_D\leq1$ is the continuation-disagreement threshold.

Segment-level commitment is joint. Let $\mathcal{A}_t$ denote the set of mismatches still pending after position $t$ is processed, including any mismatch admitted at $t$. PEND commits the current segment when
\begin{equation}
    \mathcal{A}_t=\varnothing.
    \label{eq:joint-commit}
\end{equation}
When this condition holds, PEND commits $d_{m_{\mathrm{anc}}:t}$ and resumes from $t+1$ using the remaining cached target outputs. Once all $V$ draft positions have been accepted or committed, PEND additionally emits $y_{V+1}^\star$ as the target-model bonus token.

The update order is essential: if position $t$ both completes an earlier mismatch and is itself a mismatch, testing joint commitment before admitting $t$ would commit through the new mismatch even though it has accumulated no post-mismatch evidence.

\paragraph{Bounded verification and early rejection.}
The shared boundary $B$ limits the evidence available to each pending mismatch. After processing position $t$, let $R_t:=B-t$ denote the number of remaining positions. Under an optimistic continuation in which every remaining position contributes the maximum evidence mass and no additional disagreement, define
\begin{equation}
    Z_m^{\mathrm{best}}(t) := Z_m(t)+R_t, \quad
    D_m^{\mathrm{best}}(t) := \frac{N_m(t)}{Z_m(t)+R_t+\epsilon}.
\end{equation}
These quantities respectively upper-bound the evidence mass that can be accumulated and lower-bound the normalized disagreement that can be attained by the boundary. If
\begin{equation}
    Z_m^{\mathrm{best}}(t)<Z_{\mathrm{req}}(m)
    \quad\text{or}\quad
    D_m^{\mathrm{best}}(t)>\tau_D,
    \label{eq:optimistic-rejection}
\end{equation}
then mismatch $m$ cannot complete by $B$, so PEND rejects the segment anchored at $m_{\mathrm{anc}}$.

Appendix~\ref{app:proof-early-rejection} shows that Equation~(\ref{eq:optimistic-rejection}) can only advance a rejection that is already unavoidable under the fixed boundary. Otherwise, verification continues until all pending mismatches complete or $B$ is reached; any state still pending at $B$ also triggers rejection. On rejection, PEND emits $y_{m_{\mathrm{anc}}}^\star$ and discards $d_{m_{\mathrm{anc}}:V}$.

Appendix~\ref{app:algorithm} provides the complete procedure in Algorithm~\ref{alg:risk-aware-verification}. Across commit-and-resume invocations, a cached position already scanned by one invocation is not revisited by a later continuation scan, and at most $O(W_{\max})$ mismatch states coexist. The verifier therefore requires $O(VW_{\max})$ control work and $O(W_{\max})$ auxiliary state, with no additional target-model forward pass. Appendix~\ref{app:proof-complexity} gives the formal argument.

%% file: sections/05_01_experimental_setup.tex
\section{Experiments}
\label{sec:experiments}

\subsection{Experimental Setup}
\label{sec:experimental-setup}

\noindent\textbf{Models and Benchmarks.}
We evaluate PEND using two draft-target model pairs:
Qwen2.5-7B-Instruct $\rightarrow$ Qwen2.5-32B-Instruct
\citep{qwen25technicalreport2024}
and Llama-3.1-8B-Instruct $\rightarrow$ Llama-3.1-70B-Instruct
\citep{llama3herd2024}.
We evaluate on four benchmarks spanning code generation, mathematical reasoning,
multi-hop question answering, and open-ended instruction following:
HumanEval+ \citep{chen2021humaneval,evalplus2023},
GSM8K \citep{gsm8k2021},
HotpotQA \citep{hotpotqa2018},
and MT-Bench \citep{mtbench2023}.

\noindent\textbf{Baselines and Evaluation Metrics.}
We compare PEND against vanilla SD
\citep{leviathan2023fast}, SelfJudge \citep{selfjudge2025},
MARS \citep{mars2026}, FLy \citep{fly2026}, and LinguaSpec
\citep{linguaspec2026}.
These baselines cover strict verification (vanilla SD) and three complementary relaxed-verification paradigms: learned verification
(SelfJudge), training-free local-evidence verification (MARS), and continuation-evidence verification (FLy and LinguaSpec).
For task quality, we report Pass@1 on HumanEval+, exact match (EM) on GSM8K, answer F1 on HotpotQA (all in \%), and judge score (JS) on MT-Bench (1-10). For efficiency, we report throughput (tokens/s), time per output token (TPOT; ms/token), speedup ($\times$) relative to target-only decoding, and MAT (tokens/round), defined as the mean number of emitted tokens per draft round, including the target-model bonus token when present.

\noindent\textbf{Implementation Details.}
Unless otherwise stated, all experiments use greedy decoding, BF16 inference, and a batch size of 1.
In the main comparison, all speculative methods use the same proposal length of $K=15$. Shared decoding settings are standardized across methods, while verifier-specific baseline rules and parameters follow the corresponding papers or released implementations when available.
Qwen experiments use two NVIDIA A800-SXM4-80GB GPUs, whereas Llama experiments use two NVIDIA H20-96GB GPUs; all methods within each model-benchmark setting use the same hardware configuration. All main-comparison metrics are averaged over three independent runs; throughput additionally reports the sample standard deviation to characterize runtime variability.
Additional implementation details are provided in Appendix~\ref{app:verifier-settings}.

%% file: sections/05_02_performance_comparison.tex
\subsection{Performance Comparison}
\label{sec:main-results}
\label{sec:qwen-a800-results}

\input{tables/combined_main_results}
\noindent\textbf{Comparison with Strict Verification.}
Across all eight model-benchmark settings, PEND increases throughput over vanilla SD by 46.6-70.3\%, with an average gain of 57.2\% (Table~\ref{tab:main-results}).
The largest improvement occurs on Llama/HotpotQA, where throughput increases from 19.46 to 33.15 tokens/s.
At the same time, task quality remains close to strict verification across benchmarks: PEND achieves higher scores on Qwen/HotpotQA and Llama/HumanEval+, while showing only small variations in the remaining settings.
PEND also increases MAT across all settings, confirming that the end-to-end speedups are accompanied by more effective reuse of draft tokens beyond the first mismatch.
Overall, these results demonstrate that PEND consistently translates additional post-mismatch draft reuse into substantial decoding acceleration while largely preserving the task quality of strict verification.

\noindent\textbf{Comparison with Relaxed Verifiers.}
Among the relaxed-verification baselines, FLy and LinguaSpec are the closest methodological comparators because both exploit post-mismatch continuation evidence.
PEND achieves higher throughput than LinguaSpec in all eight settings and than FLy in seven of eight, while matching or exceeding FLy in task quality.
This consistent advantage indicates that explicitly resolving overlapping pending mismatches improves the use of continuation evidence beyond what existing deferred-verification strategies provide.
Among complementary verification paradigms, SelfJudge reaches a more aggressive reuse regime, with higher MAT, but consistently lower task quality than PEND.
MARS provides a training-free local-evidence comparison, for which PEND achieves higher task quality across all eight settings while retaining competitive efficiency.
These results show that PEND improves the quality-efficiency balance of continuation-based verification while remaining competitive across broader relaxed-verification paradigms.
{We further conduct task-specific calibration of all relaxed-verification baselines on HumanEval+ and GSM8K using a matched 10-configuration search budget (Appendix~\ref{app:task_specific_calibration}).}

\noindent
\begin{minipage}[t]{0.55\textwidth}
\vspace{0pt}
\noindent\textbf{Quality-Throughput Trade-off.} We further characterize the quality-throughput trade-off over five operating points per method on four benchmarks (Figure~\ref{fig:quality-throughput-comparison}; Appendix~\ref{app:quality-throughput-settings}). At matched or closely comparable task quality, PEND consistently achieves higher throughput than FLy, LinguaSpec, and MARS. On HumanEval+, PEND gains 13.6\% and 17.3\% over FLy and LinguaSpec, respectively, at 86.59\% Pass@1; on GSM8K, the gains are 4.7\% over FLy at 94.47\% EM and 14.6\% over LinguaSpec at 95.30\% EM. Within 0.5 F1 on HotpotQA, the throughput gains over FLy, LinguaSpec, and MARS are 3.7\%, 17.5\%, and 7.3\%, respectively; within 0.1 judge score on MT-Bench, they are 19.5\%, 38.1\%, and 13.2\%. SelfJudge achieves higher throughput, but at substantially lower task quality across all four benchmarks, so matched-quality comparisons focus on the other three baselines. Overall, PEND's efficiency advantage persists across operating points rather than arising from a single verifier configuration.

\end{minipage}%
\hfill%
\begin{minipage}[t]{0.43\textwidth}
\vspace{0pt}
\centering
\includegraphics[width=\linewidth]{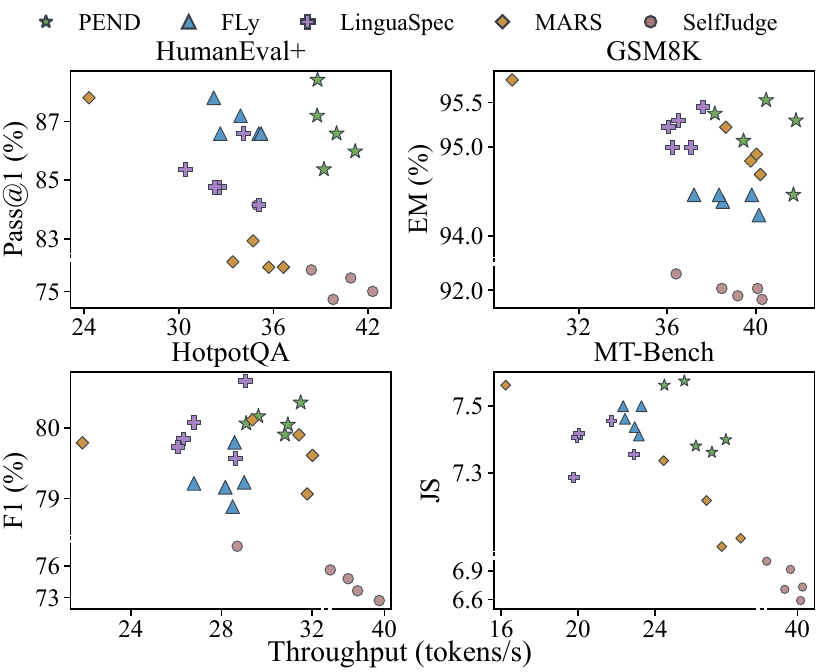}
\captionof{figure}{Quality-throughput trade-offs on Qwen2.5-7B$\rightarrow$32B across five operating points per method and four benchmarks.}
\label{fig:quality-throughput-comparison}
\end{minipage}

\par\addvspace{0.5\baselineskip}
\FloatBarrier

%% file: tables/combined_main_results.tex
\begin{table}[t]
\caption{Main results across two model pairs and four benchmarks. Values are means over three runs; throughput is reported as mean $\pm$ sample standard deviation.}
\label{tab:main-results}
\centering
\small
\setlength{\tabcolsep}{2pt}
\renewcommand{\arraystretch}{0.93}

\resizebox{\textwidth}{!}{%
\begin{tabular}{cc*{12}{c}}
\toprule

\multirow{2}{*}{Model}
& \multirow{2}{*}{Method}
& \multicolumn{3}{c}{HumanEval+}
& \multicolumn{3}{c}{GSM8K}
& \multicolumn{3}{c}{HotpotQA}
& \multicolumn{3}{c}{MT-Bench} \\

\cmidrule(lr){3-5}
\cmidrule(lr){6-8}
\cmidrule(lr){9-11}
\cmidrule(lr){12-14}

& & Pass@1 & MAT & Throughput
  & EM & MAT & Throughput
  & F1 & MAT & Throughput
  & JS & MAT & Throughput \\

\midrule

\multirow{6}{*}{Qwen}
& Vanilla SD
& \textbf{87.80}
& 9.16
& \meanstd{24.76}{0.54}
& \textbf{95.75}
& 9.80
& \meanstd{26.50}{0.23}
& 79.79
& 6.92
& \meanstd{18.83}{0.23}
& \textbf{7.53}
& 6.04
& \meanstd{16.10}{0.20} \\

& SelfJudge
& 75.00
& \textbf{15.39}
& \meanstdb{41.46}{0.42}
& 91.81
& \textbf{14.87}
& \meanstd{39.52}{0.78}
& 74.43
& \textbf{14.02}
& \meanstdb{37.62}{0.86}
& 6.85
& \textbf{15.05}
& \meanstdb{39.62}{0.75} \\

& MARS
& 82.93
& 12.87
& \meanstd{35.85}{0.31}
& 94.84
& 13.24
& \meanstd{40.02}{0.33}
& 79.91
& 10.06
& \meanstd{31.78}{0.41}
& 7.11
& 9.83
& \meanstd{26.23}{0.33} \\

& FLy
& 86.59
& 12.05
& \meanstd{34.06}{0.60}
& 94.54
& 13.03
& \meanstd{39.12}{0.86}
& 79.23
& 9.34
& \meanstd{28.37}{0.69}
& 7.37
& 8.39
& \meanstd{22.30}{0.42} \\

& LinguaSpec
& 84.76
& 11.69
& \meanstd{33.08}{0.33}
& 95.00
& 12.14
& \meanstd{37.31}{0.47}
& 80.03
& 8.49
& \meanstd{27.28}{0.71}
& 7.51
& 7.68
& \meanstd{20.23}{0.79} \\

\rowcolor{gray!15}
& PEND
& 86.59
& 13.85
& \meanstd{40.18}{0.31}
& 95.53
& 13.23
& \meanstdb{40.70}{0.89}
& \textbf{80.05}
& 9.62
& \meanstd{30.55}{0.37}
& 7.49
& 9.66
& \meanstd{26.19}{0.60} \\

\midrule

\multirow{6}{*}{Llama}
& Vanilla SD
& 73.78
& 10.78
& \meanstd{27.35}{0.39}
& \textbf{95.38}
& 9.87
& \meanstd{25.56}{0.45}
& \textbf{80.15}
& 7.62
& \meanstd{19.46}{0.18}
& \textbf{7.04}
& 7.65
& \meanstd{18.75}{0.19} \\

& SelfJudge
& 66.26
& \textbf{15.26}
& \meanstd{38.08}{0.56}
& 87.92
& \textbf{15.25}
& \meanstdb{39.64}{0.07}
& 67.44
& \textbf{15.39}
& \meanstdb{38.36}{0.12}
& 6.15
& \textbf{15.11}
& \meanstdb{34.97}{0.14} \\

& MARS
& 74.39
& 13.74
& \meanstd{38.38}{0.72}
& 95.07
& 13.17
& \meanstd{39.00}{0.61}
& 79.13
& 11.01
& \meanstd{34.75}{0.34}
& 6.84
& 11.49
& \meanstd{30.21}{0.32} \\

& FLy
& 75.61
& 13.38
& \meanstd{38.10}{0.02}
& 94.95
& 12.56
& \meanstd{37.33}{1.66}
& 77.80
& 10.57
& \meanstd{31.41}{0.22}
& 6.42
& 10.57
& \meanstd{27.98}{0.11} \\

& LinguaSpec
& 73.78
& 12.86
& \meanstd{35.71}{0.32}
& 95.15
& 12.20
& \meanstd{36.28}{0.18}
& 79.81
& 9.50
& \meanstd{30.27}{0.02}
& 6.95
& 9.46
& \meanstd{24.51}{0.27} \\

\rowcolor{gray!15}
& PEND
& \textbf{76.83}
& 14.14
& \meanstdb{41.12}{0.22}
& 95.22
& 13.10
& \meanstd{38.19}{0.47}
& 80.00
& 10.45
& \meanstd{33.15}{1.23}
& 6.94
& 10.68
& \meanstd{27.49}{0.11} \\

\bottomrule
\end{tabular}%
}

\end{table}

%% file: sections/05_03-04_ablation_and_verifier_parameter_analysis.tex
\subsection{Verifier Parameter Analysis}
\label{sec:parameter-sensitivity}

\begin{figure}[t]
    \centering
    \includegraphics[width=\linewidth]
    {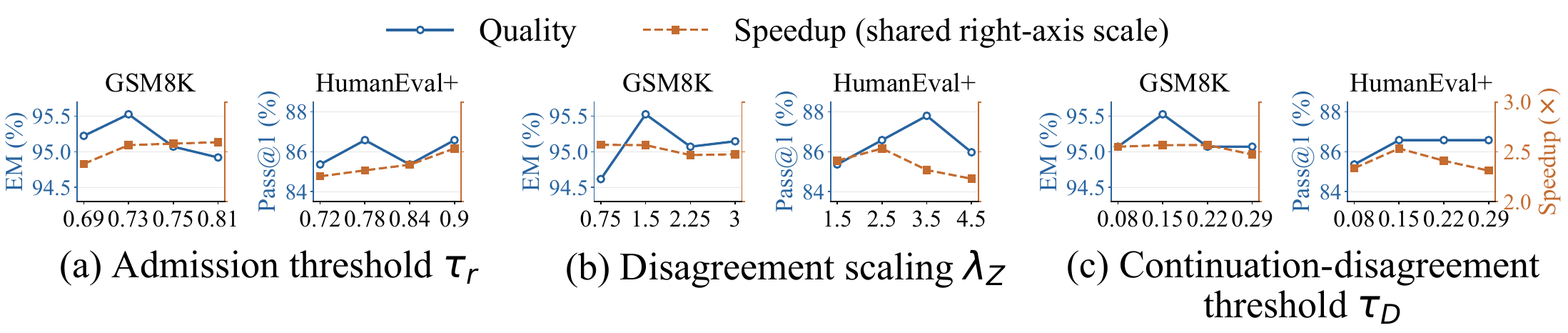}
    \caption{Sensitivity of task quality and decoding speedup to the three verifier parameters on Qwen.}
    \label{fig:parameter-sensitivity}
\end{figure}

We focus on the three verifier parameters controlling mismatch admission,
evidence requirements, and continuation-based completion.
Figure~\ref{fig:parameter-sensitivity} summarizes the quality-speedup trends,
with detailed quality, MAT, and TPOT results in
Table~\ref{tab:parameter-sensitivity-human-gsm}.
Appendix~\ref{app:parameter-sensitivity-results} further extends the sensitivity analysis to
proposal length $K$, verification window $W_{\max}$, and base evidence requirement $Z_0$.

\noindent\textbf{Local admission threshold $\tau_r$.}
Increasing $\tau_r$ admits mismatches with weaker target-relative support.
Across the tested values, MAT consistently increases and TPOT decreases on both tasks, while task quality varies non-monotonically; GSM8K reaches its highest EM at $\tau_r=0.73$
(\hyperref[fig:parameter-sensitivity]{Figure~\ref*{fig:parameter-sensitivity}(a)}).
Thus, $\tau_r$ primarily controls admission aggressiveness: more permissive admission improves draft reuse and efficiency, with task-dependent effects on
quality.

\noindent\textbf{Disagreement scaling $\lambda_Z$.}
Increasing $\lambda_Z$ imposes a larger continuation-evidence requirement on mismatches with weaker target-relative support.
Quality and efficiency vary non-monotonically across the tested values (\hyperref[fig:parameter-sensitivity]{Figure~\ref*{fig:parameter-sensitivity}(b)}), as changing $\lambda_Z$ alters which pending mismatches accumulate sufficient evidence within the
continuation window.
Thus, $\lambda_Z$ acts as a mismatch-specific evidence-calibration parameter rather than a simple global strictness control.

\noindent\textbf{Continuation-disagreement threshold $\tau_D$.}
Increasing $\tau_D$ relaxes the completion criterion, permitting
larger normalized continuation disagreement.
Raising $\tau_D$ from $0.08$ to $0.15$ improves quality and reduces TPOT on both benchmarks; at $\tau_D=0.15$, GSM8K reaches its highest EM and HumanEval+ its lowest TPOT
(\hyperref[fig:parameter-sensitivity]{Figure~\ref*{fig:parameter-sensitivity}(c)}).
Further relaxation provides little additional quality benefit, suggesting that a moderate threshold balances completion efficiency and continuation consistency.

\subsection{Ablation Study}
\label{sec:module-ablation}
\input{tables/module_ablation_humaneval_gsm8k}

\noindent\textbf{Target-Support-Adaptive Mismatch Verification.}
Removing local admission increases MAT and reduces TPOT on both tasks, but substantially degrades task quality (Table~\ref{tab:module-ablation-human-gsm}), showing that unconstrained admission trades verification reliability for more aggressive draft reuse.
Local Admission Only also lowers quality, indicating that local target support is useful for deciding whether a mismatch may be deferred but is insufficient for determining its final acceptance.
Replacing the adaptive requirement $Z_{\mathrm{req}}(m)$ with the constant $Z_0$ further reduces quality.
These ablations validate the two roles of target-relative support: admission gating and mismatch-specific evidence calibration.

\noindent\textbf{Confidence-Weighted Evidence Accumulation.}
Uniform Evidence Weights removes the confidence weighting in Equation~(\ref{eq:target-confidence}).
Despite similar MAT to full PEND, it lowers task quality and increases TPOT on both benchmarks.
This indicates that the benefit comes not only from accumulating continuation evidence, but also from weighting each observation by target decisiveness.

\noindent\textbf{Mismatch-Specific Concurrent Resolution.}
First-Mismatch-Only tracks only the earliest pending mismatch, so later mismatches do not maintain independent evidence histories or completion conditions.
It yields lower task quality on both tasks at similar MAT, with comparable or higher TPOT than full PEND.
Because the quality gap emerges at similar MAT, it cannot be explained by greater draft reuse; instead, it highlights the benefit of maintaining mismatch-specific verification states for overlapping decisions while sharing causally subsequent evidence.
Appendix~\ref{app:mechanism-decompositions} further decomposes the completion criteria, cross-mismatch evidence sharing, and stopping rules.

\noindent\textbf{Concurrency-Capacity Ablation.}
C1 and C2 limit the number of simultaneously pending mismatches to one and two, respectively, while Full PEND imposes no additional concurrency limit; all other verification rules and parameters remain unchanged.
As shown in Table~\ref{tab:concurrency_capacity}, increasing concurrency capacity improves MAT and decoding throughput on both tasks while reducing the total number of draft generation-target verification rounds across each evaluation set, without degrading task quality. These results highlight the contribution of concurrent mismatch handling to improving draft-token utilization and decoding efficiency.

\begin{table}[t]
\centering

\caption{{Task quality and decoding efficiency under different concurrency capacities.}}
\label{tab:concurrency_capacity}

\small
\setlength{\tabcolsep}{3pt}
\renewcommand{\arraystretch}{0.98}

\resizebox{0.94\linewidth}{!}{%
\begin{tabular}{lcccccccc}
\toprule
& \multicolumn{4}{c}{HumanEval+}
& \multicolumn{4}{c}{GSM8K} \\
\cmidrule(lr){2-5}
\cmidrule(lr){6-9}
Method
& Pass@1 (\%)
& MAT
& \shortstack{Throughput (tok/s)}
& Rounds
& EM (\%)
& MAT
& \shortstack{Throughput (tok/s)}
& Rounds \\
\midrule

C1
& 85.37 & 12.52 & 33.71 & 4977
& 95.15 & 12.64 & 36.29 & 26313 \\

C2
& 85.98 & 13.64 & 38.72 & 4627
& \textbf{95.53} & 13.13 & 40.11 & 25370 \\

\rowcolor{gray!10}
PEND (Full)
& \textbf{86.59}
& \textbf{13.85}
& \textbf{39.41}
& \textbf{4569}
& \textbf{95.53}
& \textbf{13.19}
& \textbf{40.57}
& \textbf{25293} \\

\bottomrule
\end{tabular}
}
\end{table}

%% file: tables/module_ablation_humaneval_gsm8k.tex
\begin{table}[t]
\caption{Core design ablations on Qwen2.5-7B$\rightarrow$32B across GSM8K and HumanEval+.}
\label{tab:module-ablation-human-gsm}
\centering
\small
\renewcommand{\arraystretch}{0.93}
\setlength{\tabcolsep}{3pt}

\begin{tabularx}{\textwidth}{
>{\raggedright\arraybackslash}p{0.32\textwidth}
*{6}{>{\centering\arraybackslash}X}
}
\toprule

\multirow{2}{*}{Variant}
& \multicolumn{3}{c}{GSM8K}
& \multicolumn{3}{c}{HumanEval+} \\
\cmidrule(lr){2-4}\cmidrule(lr){5-7}

& EM
& MAT
& TPOT
& Pass@1
& MAT
& TPOT \\

\midrule

w/o Local Admission
& 93.48
& \textbf{15.09}
& \textbf{21.83}
& 81.71
& \textbf{14.43}
& \textbf{24.19} \\

Local Admission Only
& 94.77
& 13.75
& 24.20
& 82.93
& 13.96
& 26.35 \\

Constant Evidence Requirement
& 94.62
& 13.49
& 24.04
& 84.76
& 13.62
& 26.64 \\

Uniform Evidence Weights
& 94.69
& 13.43
& 25.17
& 84.15
& 13.40
& 27.03 \\

First-Mismatch-Only
& 94.92
& 13.45
& 23.94
& 84.76
& 13.39
& 27.24 \\

\rowcolor{gray!15}
PEND (Full)
& \textbf{95.53}
& 13.24
& 23.97
& \textbf{86.59}
& 13.85
& 24.67 \\

\bottomrule
\end{tabularx}
\end{table}

%% file: sections/05_05_batch_size_scalability.tex
\subsection{Batch-Size Scalability with vLLM}
\label{sec:batch_scalability}

\begin{wraptable}{r}{0.53\linewidth}
\vspace{-1.2\baselineskip}
\centering

\caption{Decoding speedups and verification-logic overhead across batch sizes.}
\label{tab:batch_scalability}

\small
\setlength{\tabcolsep}{3pt}

\begin{tabular}{@{}lcccc@{}}
\toprule
Batch size & 2 & 4 & 8 & 16 \\
\midrule
PEND / Target-only
& $2.38\times$ & $2.43\times$ & $2.39\times$ & $2.25\times$ \\

PEND / Vanilla SD
& $1.51\times$ & $1.50\times$ & $1.51\times$ & $1.49\times$ \\

Logic overhead (\%)
& 0.120 & 0.157 & 0.210 & 0.273 \\
\bottomrule
\end{tabular}

\end{wraptable}

We evaluate PEND's batched-inference scalability using vLLM, the Qwen2.5-7B$\rightarrow$32B model pair, and the full HumanEval+ benchmark. Under identical settings, we compare PEND against target-only decoding and vanilla SD in terms of throughput, task-quality consistency, and verification-logic overhead, defined as the fraction of total generation time spent on pending-state management, evidence accumulation, and verification decisions, excluding target-model forward computation.

As shown in Table~\ref{tab:batch_scalability}, PEND achieves $1.49$--$1.51\times$ and $2.25$--$2.43\times$ speedups over vanilla SD and target-only decoding, respectively, at each batch size. It maintains identical Pass@1 and per-task outputs across batch sizes, showing no additional task-quality degradation. Verification-logic overhead increases with batch size but remains negligible ($0.120\%$--$0.273\%$ of total generation time), demonstrating that PEND retains its throughput and quality advantages with minimal overhead. Detailed measurements are provided in Appendix~\ref{app:batch_scalability}.

%% file: sections/06_conclusion.tex
\section{Conclusion}
\label{sec:conclusion}

Deferring mismatch decisions allows later mismatches to arise before earlier ones resolve, turning speculative verification into a concurrent decision problem.
PEND addresses this setting by maintaining separate verification states for pending mismatches while sharing subsequent cached target outputs as evidence.
Across all eight evaluated settings, PEND improves throughput over vanilla SD while maintaining task quality close to strict verification and achieving better quality-efficiency trade-offs than prior continuation-based verifiers.
The First-Mismatch-Only ablation yields lower task quality despite similar MAT, supporting the need to resolve overlapping mismatches independently.
The concurrency capacity and batch size ablations confirm improved decoding efficiency without task-quality degradation, while PEND retains its throughput advantage over vanilla SD as batch size increases.
Effective deferred verification, therefore, depends not only on using post-mismatch evidence but also on how concurrent mismatch decisions are represented and resolved.

%% file: sections/ai_use_statement.tex
\subsection*{AI Use Statement}

During the preparation of this manuscript, an LLM was used solely for language editing, including grammatical correction and improvements to wording, clarity, and readability.

%% file: sections/reproducibility_statement.tex
\subsection*{Reproducibility Statement}

We provide the methodological details, algorithmic procedures, implementation
choices, experimental configurations, and evaluation protocols needed to
reproduce our results. Appendix~\ref{app:verifier-settings} further documents
the evaluation protocol and the final PEND configuration for each benchmark.
For main comparisons, repeated measurements were performed after final
configuration selection, with throughput variability reported using the sample
standard deviation. We will release the accompanying code and experimental
configurations to facilitate independent reproduction of our results.

%% file: appendices/appendix2.tex
\section{PEND Verification Algorithm}
\label{app:algorithm}

Algorithm~\ref{alg:risk-aware-verification} gives the complete PEND verification procedure using the cached target outputs from a single target-model verification pass. Each continuation-verification invocation is anchored at the first mismatch at or after the current resume position. The first invocation is anchored at $m_{\mathrm{anc}}=m_0$; after a segment is committed, verification may resume from a later anchor. At each scanned position, the current observation first updates all causally earlier pending mismatches and is then used to admit a new mismatch, if present. If all $V$ draft positions are eventually accepted or committed, PEND additionally emits $y_{V+1}^\star$ as the target-model bonus token. For brevity, Algorithm~\ref{alg:risk-aware-verification} suppresses the scan-position argument and uses $N_m$, $Z_m$, and $A$ for the current values of $N_m(t)$, $Z_m(t)$, and $A_t$, respectively.

\begin{algorithm}[H]
\caption{PEND Verification}
\label{alg:risk-aware-verification}
\begin{algorithmic}[1]

\REQUIRE Verification span $d_{1:V}$, cached target distributions
$\{q_t\}_{t=1}^{V+1}$, parameters $\tau_r$, $\tau_D$, $Z_0$,
$\lambda_Z$, and $W_{\max}$

\STATE Set resume index $s\gets 1$.

\WHILE{$s\le V$}

    \STATE Let $m_{\mathrm{anc}}$ be the first position in $\{s,\ldots,V\}$ such that $d_{m_{\mathrm{anc}}}\neq y_{m_{\mathrm{anc}}}^\star$.

    \IF{no such position exists}
        \STATE Accept the remaining span $d_{s:V}$, emit $y_{V+1}^\star$ as a bonus token, and return.
    \ENDIF

    \IF{$m_{\mathrm{anc}}>s$}
        \STATE Accept the exact-match prefix $d_{s:m_{\mathrm{anc}}-1}$.
    \ENDIF

    \STATE Set $B\gets\min\{m_{\mathrm{anc}}+W_{\max},V\}$ and $\mathcal{A}\gets\varnothing$, where $\mathcal{A}$ stores the pending mismatch positions.

    \FOR{$t=m_{\mathrm{anc}},\ldots,B$}

        \STATE Compute local disagreement $r_t$ using Equation~(\ref{eq:local-disagreement}).

        \IF{$t>m_{\mathrm{anc}}$}
            \STATE Compute $c_t$ using Equation~(\ref{eq:target-confidence}); for every $m\in\mathcal{A}$ with $m<t$, set $N_m\gets N_m+c_t r_t$ and $Z_m\gets Z_m+c_t$.
        \ENDIF

        \IF{$d_t\neq y_t^\star$}
            \STATE \textbf{if} $r_t>\tau_r$ \textbf{then} reject at $m_{\mathrm{anc}}$ (emit $y_{m_{\mathrm{anc}}}^\star$ and discard $d_{m_{\mathrm{anc}}:V}$) and return.
            \STATE Set $\rho_t\gets r_t/\tau_r$ and $Z_{\mathrm{req}}(t)\gets Z_0+\lambda_Z\rho_t$.
            \STATE Initialize $N_t\gets0$ and $Z_t\gets0$, and add $t$ to $\mathcal{A}$.
        \ENDIF

        \STATE Remove from $\mathcal{A}$ every mismatch $m$ whose current accumulators satisfy Equation~(\ref{eq:state-completion}) at position $t$.

        \IF{$\mathcal{A}=\varnothing$}
            \STATE Commit $d_{m_{\mathrm{anc}}:t}$ and set $s\gets t+1$.
            \STATE \textbf{break}.
        \ENDIF

        \IF{$t=B$ \OR any $m\in\mathcal{A}$ satisfies Equation~(\ref{eq:optimistic-rejection})}
            \STATE Reject at $m_{\mathrm{anc}}$ (emit $y_{m_{\mathrm{anc}}}^\star$ and discard $d_{m_{\mathrm{anc}}:V}$) and return.
        \ENDIF

    \ENDFOR

\ENDWHILE

\STATE Emit $y_{V+1}^\star$ as a bonus token and return.

\end{algorithmic}
\end{algorithm}
\section{Theoretical Guarantees for PEND}
\label{app:theory}

This appendix formalizes verifier-level properties of the three mechanisms introduced in Section~\ref{sec:method}: \emph{Target-Support-Adaptive Mismatch Verification}, \emph{Confidence-Weighted Evidence Accumulation}, and \emph{Mismatch-Specific Concurrent Resolution}. Specifically, we establish target-relative local-regret control, a confidence-weighted continuation certificate, separability of mismatch-specific accumulators under shared evidence, and per-mismatch completion under joint commitment. We further show that early rejection is sound and that verifier-side bookkeeping remains bounded without additional target-model forward passes.

We use the notation from Sections~\ref{sec:problem}
and~\ref{sec:method}. In particular, for each draft
position $t\in[V]$, $q_t^{(1)} := q_t(y_t^\star)$ and
$q_t^{(d)} := q_t(d_t)$.
All verifier statistics analyzed below depend only on the
cached, draft-prefix-conditioned distributions
$\{q_t\}_{t=1}^{V}$ produced by the single target-model
verification pass; $q_{V+1}$ is used only to produce the
target-model bonus token when the full draft span is
accepted or committed. None of the results assumes that
these cached distributions are recomputed after correcting
an earlier mismatch.

We assume
\begin{equation}
0<\tau_r<1,\quad
0\leq\tau_D\leq1,\quad
Z_0>0,\quad
\lambda_Z\geq0,\quad
W_{\max}\geq1,
\end{equation}
together with the numerical stabilizer $\epsilon>0$ used in the normalized continuation disagreement. We analyze the ideal softmax probabilities induced by finite logits, so all probabilities appearing in logarithmic quantities are strictly positive. For readability, we omit the fixed floating-point comparison tolerance used in the implementation; the same tolerance is applied consistently to completion and rejection comparisons. Unless stated otherwise, the results concern the full verifier in Algorithm~\ref{alg:risk-aware-verification}.

For later use, define the target-relative local log regret
\begin{equation}
\ell_t
:=
\log\frac{q_t^{(1)}}{q_t^{(d)}}
=
-\log(1-r_t),
\label{eq:app-local-log-regret}
\end{equation}
and $L_r:=-\log(1-\tau_r)$, $\kappa_r:=\frac{L_r}{\tau_r}$.
An exact match satisfies $r_t=\ell_t=0$. Under a top-probability tie, the converse need not hold: deterministic tie-breaking may classify $d_t$ as a mismatch even when $q_t^{(d)}=q_t^{(1)}$, in which case $r_t=\ell_t=0$. The results below remain valid in this case.

\subsection{Target-Support-Adaptive Mismatch Verification: Local Regret Control}
\label{app:proof-local-regret}

The local admission gate bounds the target-relative local log regret of every mismatch admitted to continuation verification. Moreover, the normalized local disagreement $\rho_m$ upper-bounds the normalized log regret, giving the adaptive evidence requirement a deterministic interpretation.

\begin{proposition}[Regret-controlled admission and evidence requirement]
\label{prop:regret-controlled-admission}
Let $m$ be a mismatch admitted by the local admission gate. Then
\begin{equation}
0\leq \ell_m\leq L_r,
\label{eq:app-local-regret-cap}
\end{equation}
and, since an admitted mismatch satisfies $0\leq r_m\leq\tau_r$,
\begin{equation}
\frac{\ell_m}{L_r}
\leq
\rho_m
=
\frac{r_m}{\tau_r}
\leq1.
\label{eq:app-normalized-regret-upper}
\end{equation}
Consequently,
\begin{equation}
Z_{\mathrm{req}}(m)
=Z_0+\lambda_Z\rho_m
\geq
Z_0+\frac{\lambda_Z}{L_r}\ell_m.
\label{eq:app-regret-evidence-lower}
\end{equation}
Equivalently, for every admitted mismatch,
\begin{equation}
Z_{\mathrm{req}}(m)
=
Z_0+\frac{\lambda_Z}{\tau_r}\left(1-e^{-\ell_m}\right),
\quad 0\leq\ell_m\leq L_r.
\label{eq:app-exact-regret-evidence-map}
\end{equation}
Hence the continuation-evidence requirement is nondecreasing in the mismatch's target-relative local regret, and strictly increasing when $\lambda_Z>0$.
\end{proposition}

\begin{proof}
From the definition of local disagreement, $1-r_m=\frac{q_m^{(d)}}{q_m^{(1)}}$, so Equation~(\ref{eq:app-local-log-regret}) gives $\ell_m=-\log(1-r_m)$. Because $f(r)=-\log(1-r)$ is increasing on $[0,1)$, $r_m\leq\tau_r\quad\Longrightarrow\quad\ell_m\leq-\log(1-\tau_r)=L_r$, which proves Equation~(\ref{eq:app-local-regret-cap}).

To prove Equation~(\ref{eq:app-normalized-regret-upper}), note that $f$ is convex and $f(0)=0$. For $0\leq r_m\leq\tau_r$,
\begin{equation}
f(r_m)=f\left(\frac{r_m}{\tau_r}\tau_r+\left(1-\frac{r_m}{\tau_r}\right)0\right)\leq\frac{r_m}{\tau_r}f(\tau_r).
\end{equation}
Therefore
\begin{equation}
\frac{\ell_m}{L_r}
=
\frac{f(r_m)}{f(\tau_r)}
\leq
\frac{r_m}{\tau_r}
=
\rho_m.
\end{equation}
Since $\lambda_Z\geq0$, substituting this inequality into $Z_{\mathrm{req}}(m)=Z_0+\lambda_Z\rho_m$ yields Equation~(\ref{eq:app-regret-evidence-lower}). Finally, $r_m=1-e^{-\ell_m}$ gives Equation~(\ref{eq:app-exact-regret-evidence-map}) directly.
\end{proof}

\begin{lemma}[Cumulative target-relative local log regret]
\label{lem:local-regret}
Let $C$ be a segment committed by the verifier, and let $\mathcal{M}_C$ denote the mismatch positions contained in $C$. With each term evaluated under the corresponding target distribution $q_m$ from Equation~(\ref{eq:target-distribution}),
\begin{equation}
R_{\mathrm{loc}}(C)
:=
\sum_{m\in\mathcal{M}_C}\log\frac{q_m^{(1)}}{q_m^{(d)}}
\leq
|\mathcal{M}_C|L_r
=
|\mathcal{M}_C|\log\frac{1}{1-\tau_r}.
\label{eq:local-regret-bound}
\end{equation}
\end{lemma}

\begin{proof}
Every mismatch $m\in\mathcal{M}_C$ contained in a committed segment must have passed the local admission gate; otherwise, the unresolved segment would have been rejected rather than committed. Proposition~\ref{prop:regret-controlled-admission} therefore gives $\ell_m\leq L_r$ for every $m\in\mathcal{M}_C$. Summing over mismatch positions proves Equation~(\ref{eq:local-regret-bound}).
\end{proof}

Equation~(\ref{eq:local-regret-bound}) is a local bound under the cached, draft-prefix-conditioned target distributions $q_m(\cdot)=p_T(\cdot\mid x,d_{<m})$ of the current verification pass, rather than a sequence-level comparison with a counterfactual target-only trajectory.

\subsection{Confidence-Weighted Evidence Accumulation: Continuation Certificates}
\label{app:continuation-certificate}

Recall from Section~\ref{sec:continuation-consistency} that
\begin{equation}
q_t^{(2)}
:=
\max_{v\in\mathcal{Y}\setminus\{y_t^\star\}}q_t(v),
\quad
c_t
=
1-\frac{q_t^{(2)}}{q_t^{(1)}}.
\end{equation}
We first characterize $c_t$ as a relative target margin, then relate the completion statistic $D_m$ to a confidence-weighted continuation log regret.

\begin{lemma}[Relative target-margin interpretation]
\label{lem:confidence-margin}
For every draft position $t\in[V]$,
\begin{equation}
c_t=\frac{q_t^{(1)}-q_t^{(2)}}{q_t^{(1)}}.
\label{eq:app-confidence-relative-margin}
\end{equation}
If $z_t^{(1)}$ and $z_t^{(2)}$ denote the logits associated with $q_t^{(1)}$ and $q_t^{(2)}$, respectively, then
\begin{equation}
c_t
=
1-\exp\left(-\left[z_t^{(1)}-z_t^{(2)}\right]\right).
\label{eq:app-confidence-logit-gap}
\end{equation}
Hence $c_t$ is a strictly increasing transformation of the top-two logit gap. If position $t$ is a mismatch, then $c_t\leq r_t$.
\end{lemma}

\begin{proof}
Equation~(\ref{eq:app-confidence-relative-margin}) is immediate from the definition of $c_t$. Softmax probability ratios satisfy $\frac{q_t^{(2)}}{q_t^{(1)}}=\exp\left(z_t^{(2)}-z_t^{(1)}\right)$, which proves Equation~(\ref{eq:app-confidence-logit-gap}).

If $t$ is a mismatch, then $d_t\neq y_t^\star$, so by definition of $q_t^{(2)}$, $q_t^{(d)}\leq q_t^{(2)}$. Hence $\frac{q_t^{(d)}}{q_t^{(1)}}\leq\frac{q_t^{(2)}}{q_t^{(1)}}$, and therefore $r_t=1-\frac{q_t^{(d)}}{q_t^{(1)}}\geq1-\frac{q_t^{(2)}}{q_t^{(1)}}=c_t$.
\end{proof}

For an admitted mismatch $m$, define its confidence-weighted continuation log regret after processing position $t>m$ by
\begin{equation}
\overline L_m(t)
:=
\frac{\displaystyle\sum_{j=m+1}^{t}c_j\ell_j}
{Z_m(t)+\epsilon}.
\label{eq:app-weighted-continuation-regret}
\end{equation}

\begin{proposition}[Target-support-adaptive continuation certificate]
\label{prop:continuation-regret-certificate}
Consider a mismatch $m$ contained in a segment eventually committed by PEND, and let $h_m$ denote the position at which mismatch $m$ completes. Then
\begin{equation}
Z_m(h_m)
\geq
Z_0+\frac{\lambda_Z}{L_r}\ell_m,
\label{eq:app-support-adaptive-mass}
\end{equation}
and
\begin{equation}
\overline L_m(h_m)
\leq
\kappa_r D_m(h_m)
\leq
\kappa_r\tau_D.
\label{eq:app-continuation-regret-certificate}
\end{equation}
Thus every committed mismatch satisfies both a target-support-adaptive evidence requirement and an explicit bound on its confidence-weighted continuation log regret.
\end{proposition}

\begin{proof}
At completion, $Z_m(h_m)\geq Z_{\mathrm{req}}(m)$, so Proposition~\ref{prop:regret-controlled-admission} yields Equation~(\ref{eq:app-support-adaptive-mass}).

Now consider any $j\in\{m+1,\ldots,h_m\}$. If $j$ is an exact match, then $r_j=\ell_j=0$. If $j$ is a mismatch, then it must have passed the local admission gate; otherwise the unresolved segment containing $m$ would have been rejected and could not later be committed. Hence, for every such $j$, $0\leq r_j\leq\tau_r$. Using the same convexity argument as in Proposition~\ref{prop:regret-controlled-admission},
\begin{equation}
\ell_j
=-\log(1-r_j)
\leq
\frac{-\log(1-\tau_r)}{\tau_r}r_j
=
\kappa_r r_j.
\label{eq:app-pointwise-continuation-regret}
\end{equation}
Multiplying by $c_j\geq0$ and summing gives
\begin{equation}
\sum_{j=m+1}^{h_m}c_j\ell_j
\leq
\kappa_r\sum_{j=m+1}^{h_m}c_jr_j
=
\kappa_rN_m(h_m).
\end{equation}
Dividing by $Z_m(h_m)+\epsilon>0$ yields $\overline L_m(h_m)\leq\kappa_rD_m(h_m)$. The completion rule in Equation~(\ref{eq:state-completion}) gives $D_m(h_m)\leq\tau_D$, proving Equation~(\ref{eq:app-continuation-regret-certificate}).
\end{proof}

Since $N_m(h_m)\leq Z_m(h_m)$ and $Z_m(h_m)\geq Z_0$ at completion, the numerical stabilizer changes the corresponding unstabilized disagreement statistic $N_m(h_m)/Z_m(h_m)$ by at most $\epsilon/Z_0$.

\subsection{Mismatch-Specific Concurrent Resolution: Accumulator Separability and Joint Commitment}
\label{app:proof-causal-completeness}

PEND allows a later observation to update several earlier pending mismatches while keeping each mismatch's evidence history and completion condition separate. We first show that sharing evidence does not numerically couple the mismatch-specific accumulators, and then show that joint commitment certifies every mismatch contained in a committed segment.

For a mismatch $m$, consider the hypothetical standalone accumulator
\begin{equation}
\widetilde N_m(t)
:=
\sum_{j=m+1}^{t}c_jr_j,
\quad
\widetilde Z_m(t)
:=
\sum_{j=m+1}^{t}c_j,
\label{eq:app-standalone-accumulator}
\end{equation}
initialized at $m$ and evaluated on the same cached target observations as PEND.

\begin{proposition}[Mismatch-specific accumulator separability]
\label{prop:concurrent-state-separability}
Fix an admitted mismatch $m$. At every position $t>m$ at which an evidence update is applied while mismatch $m$ remains pending and before the current invocation terminates,
\begin{equation}
N_m(t)=\widetilde N_m(t),
\quad
Z_m(t)=\widetilde Z_m(t).
\label{eq:app-state-separability}
\end{equation}
Consequently, whenever Algorithm~\ref{alg:risk-aware-verification} reaches the completion test for mismatch $m$ at position $t$, its mismatch-specific accumulators satisfy Equation~(\ref{eq:state-completion}) if and only if the standalone accumulator satisfies the same conditions.

The accumulators and completion test for mismatch $m$ therefore depend only on its own position, local disagreement, and causally subsequent cached observations; they do not depend on the accumulated values of any other pending mismatch.
\end{proposition}

\begin{proof}
When mismatch $m$ is admitted, $N_m(m)=Z_m(m)=0$, which agrees with Equation~(\ref{eq:app-standalone-accumulator}) before any eligible observation has been incorporated.

Assume Equation~(\ref{eq:app-state-separability}) holds after the preceding eligible position. At position $t>m$, Algorithm~\ref{alg:risk-aware-verification} updates the accumulators of every earlier mismatch that remains pending by $N_m\leftarrow N_m+c_tr_t$, $Z_m\leftarrow Z_m+c_t$. The standalone accumulator receives exactly the same increment, so Equation~(\ref{eq:app-state-separability}) continues to hold by induction.

If $t$ is itself a mismatch, it is admitted only after the observation at $t$ has updated earlier pending mismatches. It therefore begins with $N_t(t)=Z_t(t)=0$ and does not consume its own mismatch-position observation. Finally, the completion test for mismatch $m$ uses only its own $N_m(t)$, $Z_m(t)$, $Z_{\mathrm{req}}(m)$, and $\tau_D$, none of which contains another mismatch's accumulated statistics. This proves the stated separability property.
\end{proof}

Proposition~\ref{prop:concurrent-state-separability} formalizes the distinction between \emph{shared evidence} and \emph{separate decisions}. A later target observation may enter several mismatch-specific accumulators, but it does not merge their evidence histories, transfer accumulated evidence between mismatches, or change another mismatch's completion requirement. Coupling occurs only through invocation-level stopping rules: the shared boundary, joint commitment, and segment-level rejection.

\begin{proposition}[Causal per-mismatch completion]
\label{prop:causal-completeness}
For every mismatch $m$ contained in a committed segment, its mismatch-specific accumulators use evidence only from positions strictly after $m$ and, upon completion, individually satisfy both conditions in Equation~(\ref{eq:state-completion}).
\end{proposition}

\begin{proof}
The first claim follows from Proposition~\ref{prop:concurrent-state-separability}: an admitted mismatch $m$ starts with zero evidence and receives only contributions indexed by $j>m$. Now consider a committed segment $d_{m_{\mathrm{anc}}:t}$. Every mismatch contained in this segment must have passed its local admission gate and been added to the pending set; a failed gate would reject the segment anchored at $m_{\mathrm{anc}}$. The commit rule in Equation~(\ref{eq:joint-commit}) is triggered only when the pending set is empty. Because completion is the only non-rejection operation that removes a mismatch from this set, every mismatch in $d_{m_{\mathrm{anc}}:t}$ must have completed individually and therefore satisfies Equation~(\ref{eq:state-completion}).

As a boundary consequence, a mismatch created at $m=B$ has no eligible position $j>m$ within the current invocation. Its evidence mass remains zero, while $Z_{\mathrm{req}}(B)=Z_0+\lambda_Z\rho_B\geq Z_0>0$. Such a mismatch cannot complete within the invocation and cannot use evidence from positions at or before its own mismatch position.
\end{proof}

\begin{corollary}[Per-mismatch deterministic completion certificate]
\label{cor:acceptance-certificate}
For every mismatch $m$ contained in a committed segment, there exists a completion position $h_m>m$ such that
\begin{equation}
\sum_{j=m+1}^{h_m}c_j
\geq
Z_0+\lambda_Z\frac{r_m}{\tau_r}
\geq
Z_0+\frac{\lambda_Z}{L_r}\ell_m,
\label{eq:app-acceptance-mass-certificate}
\end{equation}
\begin{equation}
\sum_{j=m+1}^{h_m}c_jr_j
\leq
\tau_D\left(\sum_{j=m+1}^{h_m}c_j+\epsilon\right),
\label{eq:app-acceptance-certificate}
\end{equation}
and
\begin{equation}
\overline L_m(h_m)\leq\kappa_r\tau_D.
\label{eq:app-joint-regret-certificate}
\end{equation}
Thus every committed mismatch has its own causal evidence history, target-support-adaptive evidence requirement, and completion certificate, even when some later observations are simultaneously reused by other pending mismatches.
\end{corollary}

\begin{proof}
For an admitted mismatch, $0\leq\frac{r_m}{\tau_r}\leq1$, so Equation~(\ref{eq:risk-normalization}) gives $Z_{\mathrm{req}}(m)=Z_0+\lambda_Z\frac{r_m}{\tau_r}$. The first inequality in Equation~(\ref{eq:app-acceptance-mass-certificate}) is the evidence-mass condition in Equation~(\ref{eq:state-completion}); the second follows from Proposition~\ref{prop:regret-controlled-admission}. Multiplying the continuation-disagreement condition by the strictly positive denominator $Z_m(h_m)+\epsilon$ gives Equation~(\ref{eq:app-acceptance-certificate}). Equation~(\ref{eq:app-joint-regret-certificate}) follows from Proposition~\ref{prop:continuation-regret-certificate}.
\end{proof}

The need for mismatch-specific completion is structural rather than merely implementational.

\begin{proposition}[Earliest-mismatch completion is insufficient for joint commitment]
\label{prop:earliest-state-insufficient}
There exist valid verifier statistics for which the earliest pending mismatch completes at a position $t$ that is itself a newly admitted mismatch with zero post-mismatch evidence. Therefore, a verifier that commits solely because the earliest pending mismatch has completed cannot, in general, guarantee a completion certificate for every committed mismatch.
\end{proposition}

\begin{proof}
Consider $\tau_r=0.8$, $\tau_D=0.7$, $Z_0=0.4$, $\lambda_Z=0$, with any $\epsilon>0$. Let the current invocation be anchored at an admitted mismatch $m_{\mathrm{anc}}=1$. At position $t=2$, suppose the target distribution satisfies $q_2^{(1)}=0.50$, $q_2^{(2)}=0.25$, $q_2^{(d)}=0.20$, with the remaining probability assigned to other tokens. Position $2$ is a mismatch and $r_2=1-\frac{0.20}{0.50}=0.60\leq\tau_r$, $c_2=1-\frac{0.25}{0.50}=0.50$. Before mismatch $2$ is added to the pending set, position $2$ updates the accumulators of the earlier anchoring mismatch $m_{\mathrm{anc}}$. Hence $Z_{m_{\mathrm{anc}}}(2)=0.50\geq Z_0$, and $D_{m_{\mathrm{anc}}}(2)=\frac{0.50\times0.60}{0.50+\epsilon}<0.60<\tau_D$. Thus the anchoring mismatch can complete at position $2$.

However, because position $2$ is itself a mismatch, PEND then admits it with $N_2(2)=Z_2(2)=0$. Since $Z_{\mathrm{req}}(2)=Z_0=0.4>0$, the new mismatch cannot complete at its admission position. A verifier that committed through position $2$ solely because the anchoring mismatch $m_{\mathrm{anc}}$ had completed would therefore commit mismatch $2$ without any post-mismatch completion certificate. PEND avoids this failure by adding mismatch $2$ to the pending set before evaluating the global condition $\mathcal{A}_t=\varnothing$.
\end{proof}

The proposition is structural: it establishes the failure of per-mismatch certification, not necessarily a task-level error. It also explains the update order in Algorithm~\ref{alg:risk-aware-verification}: at position $t$, PEND first applies the observation to causally earlier pending mismatches, then admits $t$ if it is itself a mismatch, and only afterward tests whether the pending set is empty.

Joint commitment also makes commitment atomic at the unresolved-segment level: within an invocation anchored at $m_{\mathrm{anc}}$, rejection never requires rolling back a token already committed from that unresolved segment.

\subsection{Soundness of Early Rejection}
\label{app:proof-early-rejection}

PEND can reject an unresolved segment before reaching the shared boundary when even an optimistic continuation cannot satisfy a pending mismatch's completion conditions. The following result shows that this pruning rule is sound and becomes monotonically tighter as the shared boundary approaches.

\begin{proposition}[Monotone feasibility envelope and sound early rejection]
\label{prop:sound-early-rejection}
Let mismatch $m$ remain pending after the completion test at position $t$. For every later position $u\in\{t+1,\ldots,B\}$ reached before termination, any continuation of mismatch $m$ satisfies
\begin{equation}
Z_m(u)\leq Z_m^{\mathrm{best}}(t),
\label{eq:app-mass-upper}
\end{equation}
and
\begin{equation}
D_m(u)\geq D_m^{\mathrm{best}}(t).
\label{eq:app-disagreement-lower}
\end{equation}
Therefore, if
\begin{equation}
Z_m^{\mathrm{best}}(t)<Z_{\mathrm{req}}(m)
\quad\text{or}\quad
D_m^{\mathrm{best}}(t)>\tau_D,
\end{equation}
then mismatch $m$ cannot satisfy Equation~(\ref{eq:state-completion}) at any position up to the shared boundary.

Moreover, while mismatch $m$ remains pending, $Z_m^{\mathrm{best}}(t)$ is non-increasing in $t$, whereas $D_m^{\mathrm{best}}(t)$ is non-decreasing. Relative to an otherwise identical verifier that disables only early rejection, Equation~(\ref{eq:optimistic-rejection}) therefore cannot change the commit/reject outcome of the segment anchored at $m_{\mathrm{anc}}$ and can only advance an inevitable rejection.
\end{proposition}

\begin{proof}
Fix a mismatch $m$ that remains pending after the completion test at position $t$, and define the future increments for any $u\in\{t+1,\ldots,B\}$ as
\begin{equation}
\Delta Z_{t:u}:=\sum_{j=t+1}^{u}c_j,
\quad
\Delta N_{t:u}:=\sum_{j=t+1}^{u}c_jr_j.
\label{eq:app-future-increments-def}
\end{equation}
Since $0\leq c_j\leq1$ and $r_j\geq0$,
\begin{equation}
0\leq\Delta Z_{t:u}\leq u-t\leq R_t,
\quad
\Delta N_{t:u}\geq0.
\label{eq:app-future-increments}
\end{equation}
Hence
\begin{equation}
Z_m(u)
=
Z_m(t)+\Delta Z_{t:u}
\leq
Z_m(t)+R_t
=
Z_m^{\mathrm{best}}(t),
\end{equation}
which proves Equation~(\ref{eq:app-mass-upper}).

For normalized continuation disagreement,
\begin{equation}
D_m(u)=\frac{N_m(t)+\Delta N_{t:u}}{Z_m(t)+\Delta Z_{t:u}+\epsilon}
\geq\frac{N_m(t)}{Z_m(t)+\Delta Z_{t:u}+\epsilon}
\geq\frac{N_m(t)}{Z_m(t)+R_t+\epsilon}
=D_m^{\mathrm{best}}(t),
\end{equation}
proving Equation~(\ref{eq:app-disagreement-lower}). Therefore either branch of Equation~(\ref{eq:optimistic-rejection}) certifies that mismatch $m$ cannot satisfy its completion conditions before $B$.

For monotonicity, note that $R_{t+1}=R_t-1$. If mismatch $m$ remains pending after the completion test at position $t+1$, then
\begin{equation}
Z_m^{\mathrm{best}}(t+1)=Z_m(t)+c_{t+1}+R_t-1
=Z_m^{\mathrm{best}}(t)+c_{t+1}-1
\leq Z_m^{\mathrm{best}}(t).
\end{equation}
For the disagreement envelope, the numerator changes from $N_m(t)$ to $N_m(t)+c_{t+1}r_{t+1}$ and is therefore non-decreasing, while the denominator changes by $c_{t+1}-1\leq0$ and is therefore non-increasing. Since the denominator remains strictly positive because of $\epsilon$, $D_m^{\mathrm{best}}(t)$ is non-decreasing.

Finally, compare two verifiers that are identical except that one disables early rejection. Their mismatch-specific accumulators agree up to the first early-rejection trigger. At that point, the preceding argument shows that at least one pending mismatch cannot complete by $B$. Because commitment requires the pending set to become empty, the verifier without early rejection cannot commit the segment anchored at $m_{\mathrm{anc}}$ either. It must eventually reject because of a later gate failure or because the boundary is reached with an unresolved mismatch. Early rejection therefore preserves the final segment decision and changes only the stopping time.
\end{proof}

\subsection{Whole-Pass Control Complexity and Target-Forward Count}
\label{app:proof-complexity}

For an invocation anchored at $m_{\mathrm{anc}}$, $B=\min\{m_{\mathrm{anc}}+W_{\max},V\}$, so at most $B-m_{\mathrm{anc}}+1\leq W_{\max}+1$ positions are processed within that invocation, including the anchor. The mismatch-specific bookkeeping is therefore confined to a fixed-width region of the cached verification span.

\begin{proposition}[Whole-pass verifier control complexity and forward count]
\label{prop:control-complexity}
Given the target distributions produced by one verification pass, all PEND invocations induced by commit-and-resume within a valid verification span of length $V$ require $O(VW_{\max})$ verifier-side control work in the worst case and $O(W_{\max})$ auxiliary storage. For a single continuation-verification invocation, the mismatch-specific bookkeeping requires $O(W_{\max}^2)$ control work. No additional target-model forward pass is required.
\end{proposition}

\begin{proof}
Within one invocation, all pending mismatches lie inside a window containing at most $W_{\max}+1$ inspected positions. Therefore the number of simultaneously stored constant-size mismatch records is $O(W_{\max})$.

At any processed continuation position, the current observation can update all earlier pending mismatches, while the completion and early-rejection checks inspect at most the same number of states. The verifier-side control work per such position is therefore $O(W_{\max})$.

When an invocation commits at position $t$, Algorithm~\ref{alg:risk-aware-verification} resumes from position $t+1$. Hence no continuation position already processed by a completed invocation is revisited by a later invocation. Across all invocations, at most $V$ cached positions participate in continuation scans, giving $O(VW_{\max})$ accumulator-update and completion-check work.

Locating each next anchoring mismatch $m_{\mathrm{anc}}$ also scans forward from the current resume index. Because the resume index is monotone and accepted exact-match positions are not revisited, these searches contribute $O(V)$ additional comparisons over the full verification span. Since $W_{\max}\geq1$, this does not change the overall $O(VW_{\max})$ control bound.

The number of simultaneously pending mismatches is at most $O(W_{\max})$. For a single invocation, at most $W_{\max}+1$ continuation positions are processed, yielding the special-case bound $O(W_{\max}^2)$. All required quantities, including the top-1 probability, top-2 probability, draft-token probability, $r_t$, $c_t$, and the mismatch-specific accumulators, are obtained from or computed from the cached target outputs produced by the existing verification pass. The verifier therefore requires no additional target-model forward pass.
\end{proof}

When $W_{\max}$ is treated as a fixed inference-time constant, verifier-side control cost is linear in the cached verification-span length $V$. These bounds concern verifier-side control operations after the relevant target probabilities are available; end-to-end latency additionally depends on draft generation, target verification, probability extraction, memory traffic, and the realized emitted length per draft round.

\subsection{Scope of the Guarantees}
\label{app:theory-scope}

The results above characterize PEND under the cached, draft-prefix-conditioned target distributions from the current verification pass. They establish target-relative local-regret control, a confidence-weighted continuation certificate, mismatch-specific accumulator separability and per-mismatch completion under joint commitment, sound early rejection, and bounded verifier-side control without additional target-model forward passes.

These are verifier-level guarantees for the relaxed-verification setting. They do not imply exact preservation of the target model's output distribution, nor do they compare against a counterfactual target-only trajectory after an earlier mismatch has been corrected. Accordingly, task-level generation quality is evaluated empirically in Section~\ref{sec:experiments} and Appendix~\ref{app:additional-analysis}.
\section{Additional Experiments}
\label{app:additional-analysis}

\subsection{Experimental Settings}
\label{app:verifier-settings}

\paragraph{Evaluation Protocol.} We use the full evaluation sets of HumanEval+, GSM8K, and MT-Bench. For HotpotQA, all methods are evaluated on the same fixed subset of 1,024 examples from the distractor validation split, selected deterministically by proportional stratification over question type and answer form. All methods use greedy decoding and identical task prompts within each model-benchmark setting. The maximum generation length is 1,024 tokens for HumanEval+, 512 tokens for GSM8K and HotpotQA, and 1,536 tokens per turn for MT-Bench. For MT-Bench, we follow the FastChat single-answer judging protocol using \texttt{GPT-5.6-luna} with temperature 0. The judge prompt preserves the official rubric, reference-answer policy, multi-turn structure, and 1-10 rating scale, while adding prompt-injection safeguards and stricter output-format instructions. The same judging and aggregation procedure is applied to all methods. Unless otherwise stated, the main comparison reports averages over three runs, whereas the ablation and parameter analyses report single-run measurements.

\FloatBarrier

\noindent
\begin{minipage}[t]{0.54\linewidth}
\vspace{0pt}

\noindent\textbf{PEND Operating-Point Configuration.}
For the main comparison, PEND uses a benchmark-specific operating
point shared across all model-hardware settings. We fix $K=15$,
$W_{\max}=8$, $\tau_D=0.15$, and $Z_0=1.00$ globally; only
$\tau_r$ and $\lambda_Z$ vary by benchmark
(Table~\ref{tab:pend-operating-points}). For each benchmark,
$\tau_r$ and $\lambda_Z$ are selected on a held-out development
set disjoint from the evaluation examples and then frozen; the
resulting benchmark-specific configuration is shared across both
model-hardware settings.

\end{minipage}
\hfill
\begin{minipage}[t]{0.42\linewidth}
\vspace{0pt}
\centering

\input{tables/pend-operating-points}

\end{minipage}

\paragraph{Baseline Configurations.} We standardize all shared decoding and evaluation settings across methods, including the draft-target model pairs, proposal length $K$, generation limits, numerical precision, batch size, hardware, and evaluation protocol. Verifier-specific rules and parameters follow the corresponding papers or released implementations when available. We use the official FLy implementation with its reported verifier configuration. For MARS, we apply the published margin-aware verification rule and reported threshold within our common draft-model evaluation pipeline. For SelfJudge, we train a model-pair-specific verifier following the paper and select its threshold on the validation split. For LinguaSpec, we implement the published part-of-speech adaptive verification rule with the reported category-specific thresholds and verification windows. For the main comparison, we additionally report the sample standard deviation of throughput over three runs.
{A separate task-specific calibration experiment under a matched search budget is reported in Appendix~\ref{app:task_specific_calibration}.}

\subsection{Task-Specific Verifier Calibration}
\label{app:task_specific_calibration}

To assess the effect of task-specific parameter selection, we independently calibrate all relaxed-verification baselines on HumanEval+ and GSM8K under a common budget of 10 candidate configurations per method and task.
For HumanEval+, we use 128 MBPP+ tasks as the development set; for GSM8K, we use 256 training examples, excluding samples previously used for SelfJudge training or threshold calibration.
Each method undergoes a five-point coarse search followed by five locally refined configurations. We select configurations that maintain development-set quality within two percentage points of vanilla SD, prioritizing throughput and then quality among candidates within 99\% of the highest feasible throughput.
The selected configurations are frozen and evaluated on the full test sets under identical decoding and evaluation settings.

\begin{table}[t]
\centering

\caption{{Task quality and decoding efficiency after task-specific verifier calibration.}}
\label{tab:task_specific_calibration}

\small
\setlength{\tabcolsep}{5pt}
\renewcommand{\arraystretch}{1.08}

\begin{tabular}{lcccccc}
\toprule
& \multicolumn{3}{c}{HumanEval+}
& \multicolumn{3}{c}{GSM8K} \\
\cmidrule(lr){2-4}
\cmidrule(lr){5-7}

Method
& Pass@1 (\%)
& MAT
& \shortstack{Throughput (tok/s)}
& EM (\%)
& MAT
& \shortstack{Throughput (tok/s)} \\

\midrule

Vanilla SD
& \textbf{87.80}
& 9.13
& 23.70
& \textbf{95.75}
& 9.76
& 26.06 \\

SelfJudge
& 77.44
& \textbf{15.19}
& \textbf{40.39}
& 91.66
& \textbf{14.88}
& 39.40 \\

MARS
& 80.49
& 12.90
& 36.71
& 94.69
& 13.32
& \textbf{40.96} \\

FLy
& 86.59
& 12.00
& 34.10
& 94.24
& 12.88
& 38.98 \\

LinguaSpec
& 85.37
& 11.68
& 33.34
& 95.30
& 12.44
& 37.60 \\

\rowcolor{gray!15}
PEND
& 86.59
& 13.85
& 39.13
& 95.53
& 13.19
& 40.91 \\

\bottomrule
\end{tabular}

\end{table}

As shown in Table~\ref{tab:task_specific_calibration}, PEND achieves higher throughput than FLy and LinguaSpec on both benchmarks while maintaining comparable or better task quality.
On HumanEval+, SelfJudge achieves higher throughput but substantially lower Pass@1.
On GSM8K, PEND achieves throughput comparable to MARS while retaining higher EM.
These results support PEND's competitive quality-efficiency performance under task-specific calibration.

\subsection{Quality-Throughput Trade-off}
\label{app:quality-throughput-settings}

We compare PEND with SelfJudge, FLy, LinguaSpec, and MARS on HumanEval+, GSM8K, HotpotQA, and MT-Bench, using five prespecified operating points per method and task. PEND jointly varies $(\tau_r,\lambda_Z)$ using the four corners and center of a task-specific parameter grid, while fixing $\tau_D=0.15$, $Z_0=1.00$, and $W_{\max}=8$. SelfJudge varies its acceptance threshold $\theta_{\mathrm{SJ}}$. FLy varies its entropy threshold $\theta_{\mathrm{FLy}}$, LinguaSpec its content-word probability threshold $\theta_{\mathrm{LS}}$, and MARS its logit-ratio threshold $\theta_{\mathrm{MARS}}$, with all remaining verifier and drafting settings fixed as specified in Appendix~\ref{app:verifier-settings}. Following the task-shared parameterization used in the original baseline evaluations, we use the same threshold grid across tasks for each baseline, whereas PEND uses task-specific grids centered on the development-selected operating points described in Appendix~\ref{app:verifier-settings}. Table~\ref{tab:quality-throughput} reports the prespecified operating points.

\input{tables/quality_throughput}

\subsection{Additional Mechanism Decompositions}
\label{app:mechanism-decompositions}

Table~\ref{tab:additional-ablation-human-gsm} extends the core ablations in Table~\ref{tab:module-ablation-human-gsm} by isolating three design components of mismatch-specific concurrent resolution: the two completion conditions, causal cross-mismatch evidence sharing, and the invocation-level stopping rules.

\input{tables/additional_ablation_humaneval_gsm8k}

\noindent\textbf{Completion Conditions.} Unlike the Constant Evidence Requirement ablation in Table~\ref{tab:module-ablation-human-gsm}, removing the evidence-mass requirement here eliminates the evidence-mass completion condition itself. This lowers quality on both tasks, most sharply on HumanEval+, and increases TPOT despite comparable or slightly higher MAT. The degradation at similar draft reuse indicates the importance of accumulating sufficient evidence mass before a pending mismatch can resolve. Removing the continuation-disagreement condition together with its paired disagreement-based early-rejection check also increases TPOT; GSM8K EM decreases, whereas HumanEval+ Pass@1 remains unchanged. The two completion conditions therefore play complementary roles: evidence mass controls the quantity of accumulated continuation evidence, while continuation disagreement controls its consistency. Because the latter ablation also removes its paired feasibility check, its efficiency effect reflects the disagreement branch as a whole.

\noindent\textbf{Causal Cross-Mismatch Evidence Sharing.} Removing cross-mismatch evidence sharing lowers quality and increases TPOT on both benchmarks, with a larger quality degradation on HumanEval+. Notably, GSM8K MAT remains essentially unchanged relative to full PEND while both quality and TPOT worsen. The degradation therefore cannot be explained simply by a change in draft reuse. Instead, it highlights the value of reusing the same causally eligible cached observation across multiple pending mismatches while keeping their accumulators and completion conditions mismatch-specific.

\noindent\textbf{Invocation-Level Stopping Rules.} Disabling both commit-and-resume and early rejection lowers MAT and increases TPOT on both benchmarks without a consistent improvement in task quality. Retaining commit-and-resume alone recovers nearly all of the GSM8K efficiency but remains less efficient than full PEND on HumanEval+, whereas retaining early rejection alone is less efficient than full PEND on both tasks. The two rules play complementary roles: commit-and-resume ends an invocation once all pending mismatches have completed and resumes verification from the remaining cached target outputs, whereas early rejection stops processing once completion becomes infeasible within the shared verification boundary.

\subsection{Additional Verifier Parameter Analysis}
\label{app:parameter-sensitivity-results}

Table~\ref{tab:parameter-sensitivity-human-gsm} reports the full quality, MAT, and TPOT measurements for the $\tau_r$, $\lambda_Z$, and $\tau_D$ sweeps shown in Figure~\ref{fig:parameter-sensitivity}. Table~\ref{tab:additional-sensitivity-human-gsm} complements these main-text analyses with proposal length $K$, verification window $W_{\max}$, and base evidence requirement $Z_0$.

\input{tables/parameter_sensitivity_humaneval_gsm8k}

\input{tables/additional_sensitivity_humaneval_gsm8k}

\noindent\textbf{Proposal Length $K$.} Increasing $K$ enlarges the candidate span and substantially increases MAT, but also raises draft-generation cost. $K=15$ gives the lowest observed TPOT on both tasks; increasing to $K=20$ yields further MAT gains without improving end-to-end efficiency. These results indicate diminishing efficiency returns as the proposal length increases within the tested range.

\noindent\textbf{Verification Window $W_{\max}$.} Increasing $W_{\max}$ from 2 to 8 substantially reduces TPOT and increases MAT on both tasks by providing more subsequent positions for evidence accumulation. Extending the window to 12 yields little additional benefit on GSM8K and increases HumanEval+ TPOT, indicating that the efficiency gains largely saturate by $W_{\max}=8$.

\noindent\textbf{Base Evidence Requirement $Z_0$.} $Z_0$ sets the common minimum evidence mass required by every admitted mismatch. $Z_0=1.00$ gives the lowest TPOT on both tasks, whereas larger values can improve HumanEval+ quality at the cost of efficiency. Unlike $\lambda_Z$, which controls how the evidence requirement varies with normalized local disagreement, $Z_0$ determines the common evidence floor shared by all admitted mismatches.

\subsection{Detailed Batch-Size Scalability Results with vLLM}
\label{app:batch_scalability}

Table~\ref{tab:batch_detailed_results} reports the absolute measurements for the scalability experiments in Section~\ref{sec:batch_scalability}.
Pass@1 remains unchanged across batch sizes, at 86.59\% for both target-only decoding and vanilla SD, and 84.76\% for PEND.

\begin{table}[t]
\centering

\caption{{Detailed decoding performance and verification-logic time across batch sizes.}}
\label{tab:batch_detailed_results}

\small
\setlength{\tabcolsep}{4pt}
\renewcommand{\arraystretch}{1.08}

\begin{tabular}{c ccc ccc cc}
\toprule
\multirow{2}{*}{Batch}
& \multicolumn{3}{c}{Throughput (tok/s)}
& \multicolumn{3}{c}{Generation Time (min)}
& \multicolumn{2}{c}{PEND Verification Logic} \\
\cmidrule(lr){2-4}
\cmidrule(lr){5-7}
\cmidrule(lr){8-9}
& Target & SD & PEND
& Target & SD & PEND
& \shortstack{Avg. (ms/round)}
& \shortstack{Total (s)} \\
\midrule
2
& 25.45 & 40.20 & \textbf{60.65}
& 39.92 & 25.27 & \textbf{17.38}
& 0.476 & 1.248 \\

4
& 44.89 & 72.63 & \textbf{109.16}
& 22.63 & 13.99 & \textbf{9.66}
& 0.626 & 0.913 \\

8
& 81.79 & 129.79 & \textbf{195.82}
& 12.42 & 7.83 & \textbf{5.38}
& 0.835 & 0.676 \\

16
& 150.54 & 227.39 & \textbf{338.22}
& 6.75 & 4.47 & \textbf{3.12}
& 1.121 & 0.511 \\
\bottomrule
\end{tabular}

\end{table}

\subsection{Empirical Discriminative Value of Continuation Evidence}
\label{app:continuation_discrimination}

\paragraph{Experimental Design.}
We investigate whether PEND's continuation-based completion conditions are associated with the task-level consequences of accepting mismatching draft tokens. We consider two verification outcomes: \emph{Completed}, where an admitted mismatch satisfies its individual completion conditions and is committed, and \emph{Infeasible}, where an admitted mismatch cannot satisfy its completion conditions within the shared verification boundary after continuation observations.
From 17,827 reconstructable GSM8K mismatches, we identify 8,989 completed and committed anchoring mismatches and 224 mismatches that become individually infeasible after continuation observation. In identifying these 224 cases, we exclude mismatches with insufficient verification capacity at admission or those interrupted by other verification states. We construct one-to-one matched pairs by exactly matching the initial local disagreement $r_m$ and remaining verification capacity $B-m$, while also matching within the same 64-token generation stage and balancing concurrent-verification status. Each task contributes at most one event, resulting in 125 matched pairs from 250 distinct GSM8K tasks. The resulting groups are well balanced in generation position (SMD $= -0.040$).

\paragraph{Counterfactual Evaluation.}
For each mismatch, we generate two continuations from an identical prefix. The accept branch forces the draft token $d_m$, whereas the reject branch forces the target top-1 token $y_m^\star$. Both branches use the same Qwen2.5-32B target-only greedy decoding configuration, generation budget, and GSM8K evaluation protocol. An acceptance is classified as \emph{harmful} if the reject branch produces a correct answer while the accept branch produces an incorrect answer. We calculate the conditional harmful acceptance rate over events with correct reject branches. All 500 continuations pass prefix, forced-token, termination, and scoring checks.

\begin{table}[t]
\centering

\caption{{Task-level counterfactual correctness under matched continuation-verification outcomes on GSM8K.}}
\label{tab:continuation_discrimination}

\small
\setlength{\tabcolsep}{6pt}
\renewcommand{\arraystretch}{1.08}

\begin{tabular}{lccccc}
\toprule
Outcome
& Events
& Reject-C
& Both-C
& Harmful
& Both-I \\
\midrule
Completed
& 125 & 118 & 118 & 0 & 7 \\

Infeasible
& 125 & 121 & 117 & 4 & 4 \\

\midrule
Total
& 250 & 239 & 235 & 4 & 11 \\
\bottomrule
\end{tabular}
\end{table}

\paragraph{Results and Interpretation.}
Table~\ref{tab:continuation_discrimination} shows that the Completed group has no harmful acceptances among 118 reject-correct events, whereas the Infeasible group has four among 121. Reject-C denotes the number of events with correct reject branches and equals the sum of Both-C (Both Correct) and Harmful.
Notably, all four harmful cases in the Infeasible group exhibit zero weighted continuation disagreement ($D_m=0$) at termination, while their accumulated evidence remains below the required threshold ($Z_m<Z_{\mathrm{req}}(m)$). These cases illustrate the complementary roles of continuation consistency and evidence sufficiency.

\section{Case Study}
\label{app:case-studies}
\label{sec:case-study}

\begin{figure}[H]
  \centering
  \includegraphics[width=0.98\textwidth]{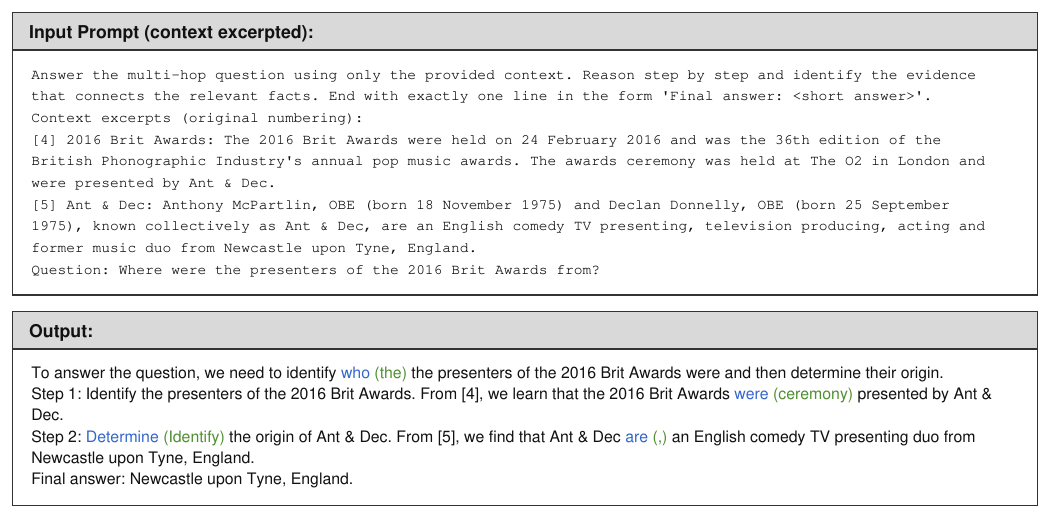}
  \caption{A HotpotQA continuation-verification example in input-output format. Blue marks selected draft tokens that are ultimately committed; green parentheses indicate the target model's local top-1 predictions at the corresponding positions conditioned on the preceding draft prefix.}
  \label{fig:hotpot-case}
\end{figure}

Figure~\ref{fig:hotpot-case} presents a HotpotQA example whose final answer, \textit{Newcastle upon Tyne, England}, matches the reference answer. The figure highlights selected token-level draft-target mismatches that are ultimately retained in the generated response. In the underlying verifier trace, later observations provide shared evidence to multiple causally eligible pending mismatches, each of which satisfies its own completion conditions before commitment. The figure shows token-level draft-target differences rather than the full verifier state; mismatch-specific evidence histories are omitted for clarity.

%% file: tables/pend-operating-points.tex
\captionof{table}{PEND operating points.}
\label{tab:pend-operating-points}

\small
\renewcommand{\arraystretch}{1.0}

\begin{tabular*}{\linewidth}{@{\extracolsep{\fill}}lcc@{}}
\toprule
Benchmark & $\tau_r$ & $\lambda_Z$ \\
\midrule
HumanEval+ & 0.90 & 2.50 \\
GSM8K      & 0.73 & 1.50 \\
HotpotQA   & 0.72 & 2.00 \\
MT-Bench   & 0.75 & 1.50 \\
\bottomrule
\end{tabular*}

%% file: tables/quality_throughput.tex
\begin{table}[t]
\caption{Prespecified operating points for the quality-throughput comparison. Following the original baseline evaluation protocols, each baseline uses a task-shared threshold grid; PEND uses task-specific $(\tau_r,\lambda_Z)$ grids centered on the development-selected operating points.}
\label{tab:quality-throughput}
\centering
\small
\renewcommand{\arraystretch}{1.10}
\setlength{\tabcolsep}{1.8pt}

\begin{tabular*}{\linewidth}{@{\extracolsep{\fill}}lccccccc@{}}
\toprule
\multirow{2}{*}{Method}
& \multirow{2}{*}{Task}
& \multirow{2}{*}{Parameter}
& \multicolumn{5}{c}{Operating points} \\
\cmidrule(lr){4-8}
& & & 1 & 2 & 3 & 4 & 5 \\
\midrule

SelfJudge
& Task-shared
& $\theta_{\mathrm{SJ}}$
& 0.10 & 0.30 & 0.50 & 0.70 & 0.90 \\

MARS
& Task-shared
& $\theta_{\mathrm{MARS}}$
& 0.80 & 0.85 & 0.90 & 0.95 & 1.00 \\

FLy
& Task-shared
& $\theta_{\mathrm{FLy}}$
& 0.10 & 0.20 & 0.30 & 0.40 & 0.50 \\

LinguaSpec
& Task-shared
& $\theta_{\mathrm{LS}}$
& 0.10 & 0.20 & 0.30 & 0.40 & 0.50 \\

\midrule

\multirow{4}{*}{PEND}
& HumanEval+
& \multirow{4}{*}{$(\tau_r,\lambda_Z)$}
& (0.85, 2.00)
& (0.85, 3.00)
& (0.95, 2.00)
& (0.95, 3.00)
& (0.90, 2.50) \\

& GSM8K
&
& (0.68, 1.00)
& (0.68, 2.00)
& (0.78, 1.00)
& (0.78, 2.00)
& (0.73, 1.50) \\

& HotpotQA
&
& (0.67, 1.75)
& (0.67, 2.25)
& (0.77, 1.75)
& (0.77, 2.25)
& (0.72, 2.00) \\

& MT-Bench
&
& (0.70, 1.00)
& (0.70, 2.00)
& (0.80, 1.00)
& (0.80, 2.00)
& (0.75, 1.50) \\

\bottomrule
\end{tabular*}
\end{table}

%% file: tables/additional_ablation_humaneval_gsm8k.tex
\begin{table}[t]
\caption{Additional verifier decompositions on Qwen2.5-7B$\rightarrow$32B.}
\label{tab:additional-ablation-human-gsm}
\centering
\small
\renewcommand{\arraystretch}{1.0}
\setlength{\tabcolsep}{2.5pt}

\begin{tabularx}{\textwidth}{
>{\raggedright\arraybackslash}p{0.44\textwidth}
*{6}{>{\centering\arraybackslash}X}
}
\toprule

\multirow{2}{*}{Variant}
& \multicolumn{3}{c}{GSM8K}
& \multicolumn{3}{c}{HumanEval+} \\
\cmidrule(lr){2-4}\cmidrule(lr){5-7}

& EM
& MAT
& TPOT
& Pass@1
& MAT
& TPOT \\

\midrule

w/o Evidence-Mass Requirement
& 94.84
& \textbf{13.63}
& 24.95
& 82.32
& \textbf{13.95}
& 26.20 \\

w/o Continuation-Disagreement Criterion
& 95.07
& 13.36
& 25.10
& \textbf{86.59}
& 13.16
& 27.95 \\

w/o Cross-Mismatch Evidence Sharing
& 95.30
& 13.23
& 24.84
& 83.54
& 12.76
& 27.43 \\

w/o Commit-and-Resume \& Early Rejection
& 95.15
& 12.85
& 26.36
& \textbf{86.59}
& 12.30
& 28.95 \\

Commit-and-Resume Only
& 95.07
& 13.40
& 24.20
& \textbf{86.59}
& 13.14
& 28.24 \\

Early Rejection Only
& 95.15
& 12.85
& 25.16
& \textbf{86.59}
& 12.30
& 29.59 \\

\rowcolor{gray!15}
PEND (Full)
& \textbf{95.53}
& 13.24
& \textbf{23.97}
& \textbf{86.59}
& 13.85
& \textbf{24.67} \\

\bottomrule
\end{tabularx}
\end{table}

%% file: tables/parameter_sensitivity_humaneval_gsm8k.tex
\begin{table}[t]
\caption{Verifier parameter measurements corresponding to the main-text sensitivity analyses on Qwen2.5-7B$\rightarrow$32B across GSM8K and HumanEval+.}
\label{tab:parameter-sensitivity-human-gsm}
\centering
\small
\renewcommand{\arraystretch}{1.0}
\setlength{\tabcolsep}{0.9pt}

\begin{tabular*}{\textwidth}{@{\extracolsep{\fill}}ccccccccc@{}}
\toprule

\multirow{2}{*}{Parameter}
& \multicolumn{4}{c}{GSM8K}
& \multicolumn{4}{c}{HumanEval+} \\
\cmidrule(lr){2-5}\cmidrule(lr){6-9}

& Value & EM & MAT & TPOT
& Value & Pass@1 & MAT & TPOT \\

\midrule

\multirow{4}{*}{$\tau_r$}
& 0.69
& 95.22
& 12.97
& 25.86
& 0.72
& 85.37
& 12.78
& 27.73 \\

& 0.73
& \textbf{95.53}
& 13.24
& 23.97
& 0.78
& \textbf{86.59}
& 13.14
& 27.01 \\

& 0.75
& 95.07
& 13.40
& 23.83
& 0.84
& 85.37
& 13.53
& 26.37 \\

& 0.81
& 94.92
& \textbf{13.70}
& \textbf{23.70}
& 0.90
& \textbf{86.59}
& \textbf{13.85}
& \textbf{24.67} \\

\midrule

\multirow{4}{*}{$\lambda_Z$}
& 0.75
& 94.62
& \textbf{13.46}
& \textbf{23.94}
& 1.50
& 85.37
& 13.39
& 25.93 \\

& 1.50
& \textbf{95.53}
& 13.24
& 23.97
& 2.50
& 86.59
& \textbf{13.85}
& \textbf{24.67} \\

& 2.25
& 95.07
& 13.31
& 24.94
& 3.50
& \textbf{87.80}
& 12.88
& 26.97 \\

& 3.00
& 95.15
& 13.16
& 24.86
& 4.50
& 85.98
& 12.46
& 28.03 \\

\midrule

\multirow{4}{*}{$\tau_D$}
& 0.08
& 95.07
& 13.33
& 24.12
& 0.08
& 85.37
& 13.06
& 26.76 \\

& 0.15
& \textbf{95.53}
& 13.24
& 23.97
& 0.15
& \textbf{86.59}
& \textbf{13.85}
& \textbf{24.67} \\

& 0.22
& 95.07
& \textbf{13.41}
& \textbf{23.96}
& 0.22
& \textbf{86.59}
& 13.16
& 25.93 \\

& 0.29
& 95.07
& \textbf{13.41}
& 24.88
& 0.29
& \textbf{86.59}
& 13.16
& 27.04 \\

\bottomrule
\end{tabular*}
\end{table}

%% file: tables/additional_sensitivity_humaneval_gsm8k.tex
\begin{table}[t]
\caption{Additional parameter analysis on Qwen2.5-7B$\rightarrow$32B across GSM8K and HumanEval+.}
\label{tab:additional-sensitivity-human-gsm}
\centering
\small
\renewcommand{\arraystretch}{1.0}
\setlength{\tabcolsep}{0.9pt}

\begin{tabular*}{\textwidth}{@{\extracolsep{\fill}}ccccccccc@{}}
\toprule

\multirow{2}{*}{Parameter}
& \multicolumn{4}{c}{GSM8K}
& \multicolumn{4}{c}{HumanEval+} \\
\cmidrule(lr){2-5}\cmidrule(lr){6-9}

& Value & EM & MAT & TPOT
& Value & Pass@1 & MAT & TPOT \\

\midrule

\multirow{4}{*}{$K$}
& 8
& 95.22
& 8.02
& 27.24
& 8
& 85.98
& 7.84
& 30.08 \\

&
12
& 95.38
& 11.15
& 24.80
& 12
& 85.37
& 11.03
& 27.15 \\

&
15
& \textbf{95.53}
& 13.24
& \textbf{23.97}
& 15
& \textbf{86.59}
& 13.85
& \textbf{24.67} \\

&
20
& 95.15
& \textbf{16.76}
& 24.07
& 20
& 85.98
& \textbf{16.55}
& 27.58 \\

\midrule

\multirow{4}{*}{$W_{\max}$}
& 2
& 95.00
& 11.29
& 30.74
& 2
& 85.98
& 10.17
& 36.78 \\

&
4
& 95.07
& 13.08
& 25.28
& 4
& 83.54
& 12.15
& 29.60 \\

&
8
& \textbf{95.53}
& 13.24
& 23.97
& 8
& \textbf{86.59}
& \textbf{13.85}
& \textbf{24.67} \\

&
12
& 95.07
& \textbf{13.41}
& \textbf{23.89}
& 12
& 85.98
& 13.27
& 26.91 \\

\midrule

\multirow{4}{*}{$Z_0$}
& 0.50
& 94.54
& \textbf{13.48}
& 24.31
& 0.50
& 85.37
& 13.43
& 26.39 \\

&
1.00
& \textbf{95.53}
& 13.24
& \textbf{23.97}
& 1.00
& 86.59
& \textbf{13.85}
& \textbf{24.67} \\

&
1.50
& 94.92
& 13.28
& 24.31
& 1.50
& \textbf{88.41}
& 12.86
& 27.37 \\

&
2.00
& 95.15
& 13.09
& 24.48
& 2.00
& 87.20
& 12.58
& 27.67 \\

\bottomrule
\end{tabular*}
\end{table}